%% file: main.tex
\documentclass[sigconf]{acmart}
\usepackage{booktabs}
\usepackage{stfloats}
\usepackage{multirow}
\usepackage{tabularx}
\usepackage{amsmath}
\usepackage{algorithm}
\usepackage{algpseudocode}
\usepackage{xcolor}
\usepackage{colortbl}
\definecolor{resultbest}{HTML}{DDEEDD}
\definecolor{resultsecond}{HTML}{FFF0B3}
\newcommand{\edgar}{\textsc{Edgar}}
\newcommand{\na}{\textemdash}
\newcommand{\stoprec}{\textsc{Stop}}
\newcommand{\frameworkasset}{figures/edgar-framework.pdf}
\newcommand{\dependencyasset}{figures/edgar-dependency.pdf}
\setcopyright{none}
\acmConference[WWW '27]{The ACM Web Conference 2027}{May 10--14, 2027}{Dublin, Ireland}
\acmBooktitle{Proceedings of the ACM Web Conference 2027 (WWW '27), May 10--14, 2027, Dublin, Ireland}
\acmYear{2027}
\acmDOI{}
\acmISBN{}
\begin{document}
\title[EDGAR: Experience- and Graph-Guided Recovery for Agentic Reasoning]{EDGAR: Experience- and Graph-Guided\texorpdfstring{\\}{ }Recovery for Agentic Reasoning}

\author{
 \textbf{Ruiyi Yang\textsuperscript{1,3}},
 \textbf{Du Yin\textsuperscript{1,3}},
 \textbf{Lihuan Li\textsuperscript{1,3}},
 \textbf{Hao Xue\textsuperscript{2,3,1}},
 \textbf{Flora D. Salim\textsuperscript{1,3}},
\\
 \textsuperscript{1}University of New South Wales, \\
 \textsuperscript{2}The Hong Kong University of Science and Technology
(Guangzhou), \\
\textsuperscript{3}DataCruiser,\\
 \small{
   \textbf{Correspondence:} \href{mailto:ruiyi.yang@unsw.edu.au}{ruiyi.yang@unsw.edu.au}
 }
}

\renewcommand{\shortauthors}{Yang et al.}
\renewcommand{\authors}{Ruiyi Yang\and Du Yin\and Lihuan Li\and Hao Xue\and Flora D. Salim}

\input{sections/00-abstract}
\maketitle
\input{sections/01-introduction}
\input{sections/02-related-work}
\input{sections/03-04-method}
\input{sections/05-experiments}
\input{sections/06-conclusion}

\clearpage

\bibliographystyle{ACM-Reference-Format}
\bibliography{references}
\appendix
\input{sections/appendix}
\end{document}

%% file: sections/00-abstract.tex
\begin{abstract}
LLM agents perform web and tool tasks through dependent actions, where an early error can redirect subsequent execution. Recovering requires deciding what to revise, what to retain, and how to continue within the remaining budget. We present \edgar{} (Experience- and Graph-guided Agent Recovery), a framework for adaptive recovery with a frozen language model. Successful and failed training episodes guide a verifier in diagnosing the current trajectory and provide reusable approaches for continuation. An execution dependency graph supplies revision candidates and relevant history, while a persistent fact ledger preserves gathered knowledge across recovery attempts. A learned controller combines the diagnosis, remaining budget, and previous recovery outcomes to select guided continuation, rollback, restart, or reflective restart. Alternative recovery branches executed from a common training prefix provide both supervision for scope selection and reusable episode experience. Across six benchmarks with matched per-episode budgets, \edgar{} achieves the highest average success among the evaluated methods. Its memories and controller transfer across model backbones, and measured runtime places it on the evaluated accuracy--latency frontier. 
\end{abstract}

%% file: sections/01-introduction.tex
\section{Introduction}
LLM agents perform web-facing tasks by combining information and actions across services, from retrieving evidence to selecting products and submitting answers~\cite{yao2022webshop,mialon2024gaia,krishna2025frames}. An early mistake can redirect subsequent execution, making recovery a decision about what to revise, what to retain, and how to continue. Two sources of information support this decision: experience from previous successes and failures, and dependencies within the current execution. A retrieved value may become a tool argument, while one observation may support several later decisions. An execution dependency graph makes these relations explicit by linking actions that produce information or state to those that use them. Together, experience and execution dependencies provide a basis for recovery.

Consider an agent that resolves two city identifiers, queries their populations for a requested year, and computes a ratio. If one query uses the wrong year, the ratio becomes incorrect, while the other city's result remains usable. A failed training example can help identify the mismatch, and a solved example can suggest a corrected procedure. The dependency graph connects the faulty query to the calculation and identifies the independent evidence. The agent must then decide whether corrective guidance is sufficient, whether to revise the affected steps, or whether a broader restart is needed. This example raises a joint question: \emph{how can prior recovery outcomes and current execution dependencies guide the scope of revision and subsequent continuation?}

Existing approaches provide several foundations for addressing this question. Reflexion~\cite{shinn2023reflexion} uses feedback from an attempt to guide a subsequent trial. Language Agent Tree Search (LATS)~\cite{zhou2024lats} explores alternative trajectories through search. ExpeL~\cite{zhao2024expel} and ReasoningBank~\cite{ouyang2026reasoningbank} reuse experience to improve future actions, while AgentDebug~\cite{zhu2026agentdebug} and AgentDebugX~\cite{agentdebugx2026} connect failure attribution to re-execution. These approaches establish the value of feedback, experience, exploration, and diagnosis. We focus on the recovery decision within an ongoing execution: selecting how much to revise using the diagnosed error, accumulated evidence, prior recovery outcomes, and remaining budget.

This decision introduces three challenges. First, experience must be adapted to the current task, whose entities, constraints, and observations may differ from those in a retrieved episode. Second, a diagnosis must be connected to feasible revision points and information that remains useful for continuation. Dependencies help organize these choices when observations support multiple actions or errors originate before their visible symptoms. Third, recovery consumes the same finite budget needed to complete the task. Its scope must balance the opportunity to correct an error against the cost of repeating completed work.

\begin{figure*}[t]
\centering
\includegraphics[width=0.95\textwidth]{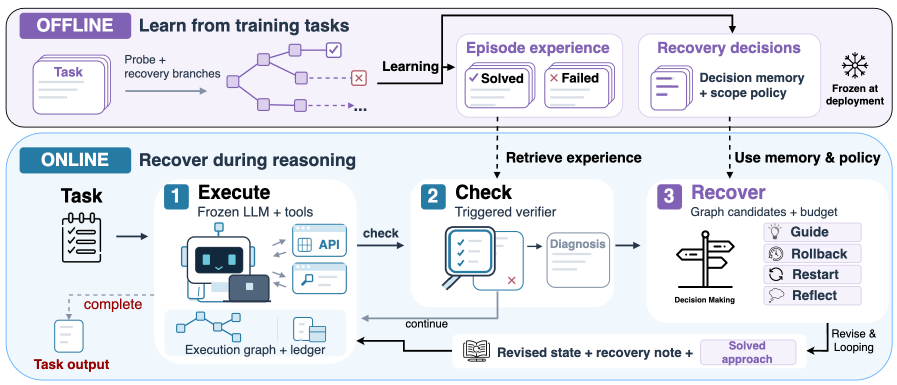}
\caption{Overview of \edgar{}. Training supplies episode experience, recovery-decision memory, and a scope policy for online recovery. Violet denotes training artifacts and recovery guidance; blue denotes current execution and evidence. Dashed arrows indicate retrieval.}
\Description{An illustrated workflow with offline and online regions. Training task records branch into solved and failed episodes and recovery-decision records, producing episode experience, decision memory, and a scope policy. Below, a robot represents the frozen LLM interacting with tools; a small graph and ledger track execution. A magnifier represents triggered verification, and a routing symbol represents recovery-scope selection. Violet arrows provide training experience and return revised state and guidance to the executor. A continuation path and a task-completion exit are shown separately.}
\label{fig:framework}
\end{figure*}

We introduce Experience- and Graph-guided Agent Recovery (\edgar{}), a framework for adaptive recovery with a frozen language model (Figure~\ref{fig:framework}). At triggered checks, a verifier uses solved and failed training episodes to identify a violated requirement and a concrete alternative. An execution dependency graph supplies candidate revision points, affected descendants, and relevant history, while a persistent fact ledger retains gathered knowledge across attempts. A learned controller combines the diagnosis, graph-derived candidates, remaining budget, and recovery-decision memory to choose guided continuation, rollback, restart, or reflective restart. The executor then resumes with the revised state, a recovery note, and a solved approach adapted to the current task.

Training connects recovery decisions to their eventual outcomes. At selected detections in training trajectories, we execute alternative recovery scopes from a common prefix and use their terminal outcomes to supervise scope selection. Successful branches also become solved examples, paired with failed probes to support later diagnosis and continuation. The resulting collection provides both recovery-decision records and reusable episode experience.

We evaluate \edgar{} on WebShop, CronQuestions, GAIA, FRAMES, ToolMaze, and ALFWorld under matched per-episode budgets. Shopping, research, and structured question answering test web-facing workflows, while tool faults and embodied interaction cover additional execution conditions. \edgar{} achieves the highest average success among the evaluated methods with Qwen3-8B and retains the leading average when its memories and controller transfer unchanged to Gemma-4-31B. Memory-matched controls support the contribution of adaptive scope selection, and a separate fresh-run study measures success and latency on the same episodes. Specifically, our contributions are:
\begin{itemize}
\item \textbf{Experience-grounded adaptive recovery.} We formulate recovery as scope selection within an ongoing agent execution. Alternative branches from a common training prefix provide supervision for the controller and reusable experience for diagnosis and continuation.
\item \textbf{Graph-guided execution revision.} We use data and state dependencies to construct revision candidates, identify affected work, and expand relevant history. Recovery updates the working trajectory while a persistent ledger preserves gathered knowledge.
\item \textbf{A budget-matched evaluation across six benchmarks.} We examine task completion, component and memory-matched scope controls, cross-backbone transfer, and measured runtime. Execution audits characterize how the recovery mechanisms are used.
\end{itemize}

%% file: sections/02-related-work.tex
\section{Related Work}
\paragraph{Interactive agents and self-correction.}
ReAct~\cite{yao2023react} interleaves reasoning with environment actions. WebGPT~\cite{nakano2021webgpt}, WebArena~\cite{zhou2024webarena}, and Mind2Web~\cite{deng2023mind2web} study interaction with web evidence and interfaces; ToolLLM~\cite{qin2024toolllm} studies API use. Self-Refine~\cite{madaan2023selfrefine} revises generated outputs using feedback, and Reflexion~\cite{shinn2023reflexion} carries verbal feedback across trials. Chain-of-Thought~\cite{wei2022cot}, Tree of Thoughts~\cite{yao2023tot}, and LATS~\cite{zhou2024lats} organize reasoning and exploration at different granularities.

\paragraph{Graph-structured reasoning and execution.}
Graph of Thoughts~\cite{besta2024got} represents intermediate thoughts and their dependencies as a graph, with operations that generate, aggregate, and refine thoughts. LLMCompiler~\cite{kim2024llmcompiler} plans function calls and their dependencies, then dispatches calls as their prerequisites become available to support parallel execution. GRADE~\cite{zhao2026grade} represents agent runs using execution and dependency layers, distinguishes the evidence supporting dependency edges, and evaluates these representations for failure prediction. These works connect graph structure to reasoning, scheduling, and execution analysis.

\paragraph{Experience and working memory.}
ExpeL~\cite{zhao2024expel} extracts insights from successful and failed attempts and retrieves successful trajectories. Synapse~\cite{zheng2024synapse} uses trajectory exemplars, and Agent Workflow Memory~\cite{wang2025awm} reuses procedural patterns. ReasoningBank~\cite{ouyang2026reasoningbank} distills strategies from experience, while AdaMEM~\cite{zhang2026adamem} refreshes strategy memory during interaction. AgentFly~\cite{zhou2025agentfly} studies adaptation through memory-based reinforcement learning. ExpGraph~\cite{expgraph2026} organizes reusable skills and failure lessons in an experience graph for retrieval; LightWM~\cite{lightwm2026} structures working memory hierarchically.

\paragraph{Attribution and recovery control.}
Failure attribution identifies the agent or step responsible for an unsuccessful execution~\cite{zhang2025whowhen}. AgentDebug~\cite{zhu2026agentdebug} uses a failure taxonomy to localize an error and guide re-execution. AgentDebugX~\cite{agentdebugx2026} integrates detection, attribution, recovery, and rerunning. STAR~\cite{yang2026star} routes among spatiotemporal specialists using typed execution outcomes.

Our work connects these directions through adaptive recovery within an ongoing agent execution. \edgar{} uses episode experience to ground diagnosis and continuation, and execution dependencies to organize revision candidates and relevant history. Alternative recovery scopes executed from a common training prefix provide supervision for selecting how much to revise under the remaining budget.

%% file: sections/03-04-method.tex
\section{EDGAR}\label{sec:method}

\paragraph{Problem setting.}
A language-model agent receives a task $q$ and interacts with an environment $\mathcal E$ through actions $a_t$ and observations $o_t$. Its working trajectory is $\tau_t=((a_1,o_1),\ldots,(a_t,o_t))$. Execution ends at environment termination, a final submission, or budget exhaustion. The budget $\mathcal B=(B_{\mathrm{llm}},B_{\mathrm{tool}},B_{\mathrm{in}},B_{\mathrm{out}})$ bounds model calls, tool calls, and input and output tokens across all attempts, including detection and recovery. Recovery decisions use the task, public observations, pending action, and remaining budget to guide continuation, revise the working trajectory, or restore an earlier environment state. Training outcomes supervise recovery components, while the executor's model parameters remain frozen.

\paragraph{Overview.}
\edgar{} combines episode experience, execution dependencies, and prior recovery outcomes to select how to revise an ongoing execution (Figure~\ref{fig:framework}). A verifier uses solved and failed episodes to diagnose errors. The execution graph supplies revision candidates and relevant history, and a learned controller selects a feasible recovery scope within the remaining budget. The revised state and experience-grounded guidance support subsequent execution. We describe the execution representation, failure checks, scope selection, and training below.

\subsection{Execution Dependency Graph}\label{sec:graph}

\paragraph{Execution graph.}
The graph $G_t=(V_t,E_t)$ represents dependencies among steps in the working trajectory. Each node corresponds to an action--observation pair, and an edge $(u,k)$ records that action $a_k$ uses a value, entity, or state variable associated with step $u$. Dependencies are extracted according to the environment's interaction structure: a WebShop purchase depends on the selected product and its options, a browsing action depends on the observation exposing its URL, and an API argument links to an earlier observation containing its value. Appendix~\ref{app:graph} specifies the extraction rules.

The graph supports both execution revision and context construction. For a diagnosed step $k$, backward breadth-first traversal collects a candidate set $R_t(k)$ containing $k$ and up to two predecessor nodes, returned in reverse chronological order. The graph also identifies up to three older dependency steps to expand in the executor's compacted context.

\begin{figure*}[t]
\centering
\includegraphics[width=\textwidth]{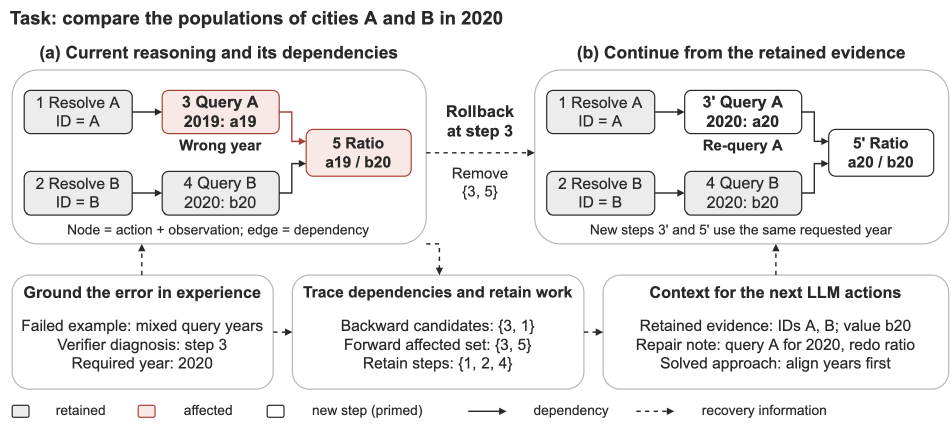}
\caption{Dependency-guided revision in a schematic stateless task. Rollback removes an erroneous query and its dependent calculation while retaining independent evidence. Gray marks retained steps, red marks affected steps, and primed white nodes denote new executions. Solid arrows denote dependencies; dashed arrows carry recovery information.}
\Description{Two dependency graphs compare the current and revised reasoning. Both contain two city-identifier branches, each followed by a population query, which merge at a ratio calculation. The first graph highlights a wrong-year query and the dependent ratio. The second retains both identifiers and the other city's correct query, then adds a corrected query and a new ratio. Three explanatory cards connect experience-grounded diagnosis to graph traversal, retained evidence, and the context used for subsequent LLM actions.}
\label{fig:dependency}
\end{figure*}

\paragraph{Execution revision.}
For stateless tasks, the affected set at a candidate revision point $r$ is
\begin{equation}
 A_t(r)=\{r\}\cup\{j\in V_t:r\leadsto j\},
 \label{eq:affected}
\end{equation}
where $\leadsto$ denotes a directed path in the extracted graph. Rollback removes $A_t(r)$ from the working trajectory and retains steps outside this dependency closure. In Figure~\ref{fig:dependency}, $A_t(3)=\{3,5\}$: the wrong-year query and its dependent ratio are removed, while the other city's result remains available for continuation. In stateful environments, rollback instead restores the chronological prefix before $r$ by resetting the environment and replaying that prefix. Appendix~\ref{app:graph} details the recovery operators.

\paragraph{Fact ledger.}
Alongside the working trajectory, \edgar{} maintains an append-only execution record that includes abandoned branches. A bounded fact ledger summarizes previously observed information from this record, including viewed products, attempted searches, page evidence, calculations, and tool outcomes. Mutable state, such as the current location, held object, or selected product options, is recomputed from the retained trajectory. The ledger therefore preserves gathered knowledge across recovery attempts, while the working trajectory determines the current execution state.

\subsection{Experience-Grounded Failure Checks}\label{sec:detection}

\paragraph{Triggering verification.}
Deterministic triggers inspect the public trajectory and pending action without an additional model call. They cover repeated actions, no-progress loops, tool errors, scheduled milestones, and a review at half the tool budget. Pre-commit checks inspect pending purchases or final submissions. For research answers, a lexical support check matches the normalized answer or all its content tokens against current-branch observations; unsupported answers request verification. Environment-specific answer-form checks can also request verification or withhold a proposed answer based on training statistics. Trigger thresholds and cooldowns appear in Appendix~\ref{app:triggers}, and answer-form options in Appendix~\ref{app:experience-options}.

\paragraph{Contrasting solved and failed experience.}\label{sec:memory}
The episode memory maintains separate indexes for solved and failed training trajectories. Each training task contributes its shortest successful trajectory among the probe and forced recovery branches, together with the failed probe when available. Given task $q$, retrieval selects
\begin{equation}
 e_q^{\sigma}=\mathop{\arg\max}_{e\in\mathcal M^{\sigma}:h(e)\ne h(q)}
 \operatorname{BM25Plus}(q,q_e),\quad \sigma\in\{+,-\},
 \label{eq:retrieval}
\end{equation}
where $q_e$ is the stored task, $h$ denotes the task hash, and $+$ and $-$ identify solved and failed episodes. The retrieved pair is cached within the episode. Selected environments additionally use solved examples for priming or distilled recovery lessons, as detailed in Appendix~\ref{app:experience-options}.

At a triggered check, the verifier receives the retrieved pair, task, trajectory, fact ledger, trigger reason, and pending action. It compares the current execution with past approaches to identify a violation of the task's requirements. One call to the same frozen model returns
\begin{equation}
 d_t=(y_t,k_t,\ell_t,\widetilde a_t,c_t),
 \label{eq:diagnosis}
\end{equation}
comprising a failure class, cited step or pending action, violated requirement, suggested alternative, and confidence. The eight failure classes cover target or argument errors, missing preconditions, navigation or search errors, loops, attribute or option errors, premature or incorrect commits, missing information or tool errors, and reasoning or calculation errors.

\paragraph{Grounding and actionability.}
A diagnosis is accepted when it cites a valid step or pending action, grounds the requirement in the current task or execution, and proposes a distinct actionable alternative with medium or high confidence. Grounding uses lexical overlap with the task, cited action, observation, or ledger. Actionability checks consider available commands, offered options, research actions, and tool-specific retry or abort rules. A diagnosis that only states that the task is unfinished is accepted only during the scheduled progress review. When no erroneous step is accepted, this review can produce an \emph{unflagged} decision with restart, reflective restart, and abstention as candidates.

\paragraph{Guiding continuation.}
After an intervention, a recovery note describes the revision, suggests a corrective action, and includes an excerpt of the retrieved solved approach for adaptation to the current task. Episode experience thus supports both diagnosing the error and continuing from the revised execution state.

\subsection{Choosing the Recovery Scope}\label{sec:controller}

\paragraph{Candidate interventions.}
For an accepted diagnosis, \edgar{} constructs four types of recovery:
\begin{itemize}
\item \textbf{Guided continuation} retains the working trajectory and supplies corrective guidance. A pending erroneous action is withheld.
\item \textbf{Rollback} revises execution at a candidate in $R_t(k)$ or at the latest completed step. Stateless tasks remove the affected set in Eq.~\eqref{eq:affected}; stateful tasks restore the retained prefix.
\item \textbf{Restart} clears the working trajectory and returns a stateful environment to its initial state.
\item \textbf{Reflective restart} generates a diagnosis-aware reflection before restarting.
\end{itemize}
The fact ledger persists across these operations. Budget checks determine which candidates are feasible: rollback and restart require at least two remaining model calls, plus two tool calls in stateful environments; reflective restart requires four model calls. The candidate set also includes $\stoprec$, which continues execution without a recovery intervention.

\paragraph{Recovery-decision memory.}
A second memory stores training decisions and the outcomes of their recovery branches. Retrieval uses the task, failure class, violated requirement, erroneous action, and trigger to find relevant records. For each record $i$, the outcome $Y_i$ of its recovery branch is compared with the outcome $Y_{i,\stoprec}$ of continuing from the same prefix without intervention. Their difference is mapped to a normalized gain:
\begin{equation}
 g_i=\operatorname{clip}_{[0,1]}\!\left(\frac12+
 \frac{Y_i-Y_{i,\stoprec}}2\right).
\end{equation}
For scope $o$ and depth bucket $b$, the controller receives
\begin{equation}
 \widehat m(o,b)=\frac{\sum_{i\in\mathcal N_{o,b}}w_i g_i+0.5}
 {\sum_{i\in\mathcal N_{o,b}}w_i+1},
 \label{eq:memory}
\end{equation}
where $\mathcal N_{o,b}$ contains retrieved records with that scope and depth bucket, and $w_i$ is the retrieval weight. This smoothed statistic summarizes the outcomes of similar recovery decisions. Additional features include scope-level statistics, support counts, and a failure-class belief combining the verifier's class indicator with retrieved class weights.

\paragraph{Scope policy and intervention gates.}
Intervention gates determine whether recovery is enabled for a given environment and trigger group, with a separate group for unflagged progress reviews. Closed symptom gates skip verification, while progress-review gates act after the review. Gates are selected through bootstrap screening followed by training-development comparisons of gate families and reopening options (Appendix~\ref{app:selection}).

When a gate permits intervention, a learned actor ranks the feasible recovery candidates. Its state $s_t$ summarizes the diagnosis, trigger, budget usage, intervention history, and memory statistics. Candidate features encode scope, depth, replay cost, dependency role, and memory support. The deployed policy averages the candidate probabilities from five fold models:
\begin{equation}
 c_t^*=\arg\max_{c\in\mathcal C_t^{\mathrm{valid}}\setminus\{\stoprec\}}
 \frac15\sum_{f=1}^{5}\pi_{\theta_f}(c\mid s_t),
 \label{eq:selection}
\end{equation}
where $\mathcal C_t^{\mathrm{valid}}$ is the feasible candidate set. A closed intervention gate or the absence of a feasible recovery candidate results in abstention.

\subsection{Learning from Forced Recovery Branches}\label{sec:training}
Training begins with a probe episode that detects failures while continuing without intervention. At the first accepted detection, and optionally at the half-budget review, we execute feasible recovery candidates and a $\stoprec$ continuation from the same prefix. Each branch runs to its terminal outcome, providing a comparison of recovery scopes at a common decision point.

For candidate $c$, the training utility combines task outcome with the additional model-call cost relative to $\stoprec$:
\begin{equation}
 r(c)=Y(c)-\lambda_{\mathrm{cost}}\,
 \max\{0,N_{\mathrm{llm}}(c)-N_{\mathrm{llm}}(\stoprec)\},
 \label{eq:reward}
\end{equation}
where $Y(c)$ is binary task success or the continuous WebShop reward, $N_{\mathrm{llm}}(c)$ counts model calls for branch $c$, and $\lambda_{\mathrm{cost}}$ controls the penalty for additional calls. Utilities are centered within each decision event. PPO~\cite{schulman2017ppo} treats each event as a one-step decision supervised by the terminal branch return. Memory-feature dropout trains the actor to use both retrieved outcome statistics and the remaining decision features.

Five-fold splits group events by training task. Out-of-fold mean outcome selects the training pool and iteration count for each environment; deployment averages the candidate probabilities of the five fold models as in Eq.~\eqref{eq:selection}. The same collection supplies solved and failed episode examples and recovery-decision records, connecting scope supervision with reusable experience. Algorithm~\ref{alg:edgar} summarizes the online recovery loop.

\begin{algorithm}[t]
\caption{\edgar{} online recovery loop.}\label{alg:edgar}
\small
\begin{algorithmic}[1]
\State Initialize working trajectory, execution graph, ledger, and recovery note
\State Load frozen memories, policy, and gates; apply selected priming
\While{the task is active and budget remains}
  \State $a\gets\textsc{Executor}(q,\tau,G,\text{ledger},\text{note})$
  \If{the selected answer-form rule withholds $a$}
    \State Set guidance note
    \State \textbf{continue}
  \EndIf
  \If{an enabled pending-action check fires}
    \If{\Call{Recover}{check, $a$}}
      \State \textbf{continue}
    \EndIf
  \EndIf
  \State Execute $a$; record $o$; update trajectory, graph, and ledger
  \If{the task is active and an enabled after-step check fires}
    \State \Call{Recover}{check, $\varnothing$}
  \EndIf
\EndWhile
\Function{Recover}{check, pending}
  \State Run one experience-conditioned verifier call
  \State Validate the diagnosis; form an unflagged review if eligible
  \If{no accepted decision or its gate is closed}
    \State \Return false
  \EndIf
  \State Retrieve decision memory; construct feasible candidates $\mathcal C_t^{\mathrm{valid}}$
  \If{$\mathcal C_t^{\mathrm{valid}}\setminus\{\stoprec\}=\varnothing$}
    \State \Return false
  \EndIf
  \State Select recovery candidate $c_t^*$ by Eq.~\eqref{eq:selection}
  \State Apply $c_t^*$; update note with the diagnosis and solved approach
  \State \Return true
\EndFunction
\end{algorithmic}
\end{algorithm}

%% file: sections/05-experiments.tex
\section{Experiments}\label{sec:exp}\label{sec:results}
\subsection{Experimental Setup}
We evaluate \edgar{} on ALFWorld, WebShop, CronQuestions, GAIA, FRAMES, and ToolMaze. The main comparison uses frozen Qwen3-8B and matched per-episode budgets, with adaptive scope selection for \edgar{}. A Gemma-4-31B comparison tests transfer with the Qwen-built memories and recovery controller held fixed.

We compare against ReAct~\cite{yao2023react}, CoT~\cite{wei2022cot}, and Reflexion~\cite{shinn2023reflexion} for direct execution and reflection; ExpeL~\cite{zhao2024expel}, ReasoningBank~\cite{ouyang2026reasoningbank}, and AdaMEM~\cite{zhang2026adamem} for experience reuse; LATS~\cite{zhou2024lats} for search; and AgentDebug~\cite{zhu2026agentdebug} and the DeepDebug component of AgentDebugX~\cite{agentdebugx2026} for failure-directed repair. ToT~\cite{yao2023tot}, GoT~\cite{besta2024got}, and LightWM~\cite{lightwm2026} provide additional ALFWorld comparisons.

We report means and sample standard deviations over three seeds, except for GAIA, FRAMES, and the targeted Gemma experience ablation, which use a single seed. GAIA and FRAMES use shared tool caches. A separate fresh-run study measures task success, model-call latency, and end-to-end time on a shared task sample. Appendix~\ref{app:setup} provides dataset details, endpoints, budget accounting, and configuration selection; Appendix~\ref{app:baselines} describes baseline adaptations.

\begin{table*}[!t]
\caption{Main results with Qwen3-8B: success (\%), mean $\pm$ sample standard deviation over seeds 17, 29, and 43. GAIA/FRAMES use seed 17 with shared tool snapshots. Off.: official ToolMaze judge; FP: the same judge on the final working path. Avg.: unweighted mean over all seven evaluation sets, using Off. or FP for both ToolMaze splits. Green/bold: best; yellow: second-best displayed mean (ties share ranks).}
\label{tab:main}
\centering\small\setlength{\tabcolsep}{2.3pt}
\begin{tabular*}{\textwidth}{@{}l@{\extracolsep{\fill}}*{11}{c}@{}}
\toprule
\multirow{2}{*}{Method} & \multirow{2}{*}{ALFWorld} & \multirow{2}{*}{WebShop} & \multirow{2}{*}{CronQ} & \multirow{2}{*}{GAIA} & \multirow{2}{*}{FRAMES} & \multicolumn{2}{c}{ToolMaze-val} & \multicolumn{2}{c}{ToolMaze-test} & \multicolumn{2}{c}{Avg.} \\
\cmidrule(lr){7-8}\cmidrule(lr){9-10}\cmidrule(l){11-12}
& & & & & & Off. & FP & Off. & FP & Off. & FP \\
\midrule
ReAct & $81.0\!\pm\!1.9$ & $24.7\!\pm\!0.4$ & $57.8\!\pm\!0.8$ & \cellcolor{resultsecond}$12.7$ & $23.0$ & $30.4\!\pm\!1.2$ & $30.4\!\pm\!1.2$ & $30.6\!\pm\!1.0$ & $30.6\!\pm\!1.0$ & $37.2$ & $37.2$ \\
Reflexion & \cellcolor{resultsecond}$86.6\!\pm\!0.4$ & $25.9\!\pm\!0.6$ & $63.1\!\pm\!0.5$ & $11.5$ & $27.5$ & $30.5\!\pm\!1.1$ & $30.5\!\pm\!1.1$ & $31.0\!\pm\!1.1$ & $31.0\!\pm\!1.1$ & $39.4$ & $39.4$ \\
CoT & $78.3\!\pm\!1.2$ & $28.0\!\pm\!1.1$ & $58.2\!\pm\!0.5$ & $10.9$ & $24.2$ & $34.2\!\pm\!0.7$ & $34.2\!\pm\!0.7$ & $37.2\!\pm\!0.8$ & \cellcolor{resultsecond}$37.2\!\pm\!0.8$ & $38.7$ & $38.7$ \\
ExpeL & $83.7\!\pm\!1.3$ & $29.7\!\pm\!2.0$ & \cellcolor{resultsecond}$77.7\!\pm\!0.5$ & $10.9$ & $21.2$ & $31.8\!\pm\!0.4$ & $31.8\!\pm\!0.4$ & $36.7\!\pm\!0.7$ & $36.7\!\pm\!0.7$ & $41.7$ & \cellcolor{resultsecond}$41.7$ \\
LATS & $74.1\!\pm\!1.7$ & $24.3\!\pm\!1.0$ & $65.2\!\pm\!0.7$ & \cellcolor{resultbest}$\mathbf{13.9}$ & \cellcolor{resultsecond}$27.9$ & \cellcolor{resultbest}$\mathbf{56.8}\!\pm\!1.7$ & $30.7\!\pm\!1.6$ & \cellcolor{resultbest}$\mathbf{62.9}\!\pm\!0.5$ & $30.3\!\pm\!1.2$ & \cellcolor{resultsecond}$46.4$ & $38.0$ \\
ReasoningBank & $80.9\!\pm\!1.2$ & $25.5\!\pm\!1.1$ & $62.0\!\pm\!0.6$ & $11.5$ & $24.5$ & $35.5\!\pm\!0.9$ & \cellcolor{resultsecond}$35.5\!\pm\!0.9$ & $31.8\!\pm\!0.9$ & $31.8\!\pm\!0.9$ & $38.8$ & $38.8$ \\
AgentDebug & $80.4\!\pm\!0.9$ & $21.3\!\pm\!0.6$ & $55.3\!\pm\!0.5$ & $12.1$ & $20.1$ & $30.6\!\pm\!2.5$ & $30.6\!\pm\!2.5$ & $31.3\!\pm\!1.4$ & $31.3\!\pm\!1.4$ & $35.9$ & $35.9$ \\
DeepDebug & $62.9\!\pm\!1.2$ & $26.6\!\pm\!1.4$ & $59.3\!\pm\!0.8$ & $9.1$ & $22.7$ & $33.2\!\pm\!0.9$ & $33.2\!\pm\!0.9$ & $34.8\!\pm\!1.3$ & $34.8\!\pm\!1.3$ & $35.5$ & $35.5$ \\
AdaMEM & $47.7\!\pm\!0.8$ & \cellcolor{resultsecond}$35.1\!\pm\!0.5$ & \na & $7.3$ & $16.7$ & \na & \na & \na & \na & \na & \na \\
\midrule
\edgar{} & \cellcolor{resultbest}$\mathbf{92.5}\!\pm\!0.2$ & \cellcolor{resultbest}$\mathbf{35.8}\!\pm\!0.8$ & \cellcolor{resultbest}$\mathbf{80.5}\!\pm\!0.1$ & \cellcolor{resultbest}$\mathbf{13.9}$ & 
\cellcolor{resultbest}$\mathbf{29.0}$ & 
\cellcolor{resultsecond}$46.2\!\pm\!0.6$ & \cellcolor{resultbest}$\mathbf{44.0}\!\pm\!1.4$ & \cellcolor{resultsecond}$49.2\!\pm\!1.3$ & \cellcolor{resultbest}$\mathbf{45.4}\!\pm\!1.4$ & \cellcolor{resultbest}$\mathbf{49.6}$ & \cellcolor{resultbest}$\mathbf{48.7}$ \\
\bottomrule
\end{tabular*}
\par\smallskip\begin{minipage}{\textwidth}\footnotesize
AdaMEM's evaluated upstream adapters do not cover CronQuestions or ToolMaze; dashes denote unavailable results. ALFWorld-only comparisons: ToT $18.0\!\pm\!1.5$, GoT $29.0\!\pm\!0.9$, LightWM $16.2\!\pm\!0.4$.
\end{minipage}
\end{table*}

\begin{table*}[!h]
\caption{Cross-backbone results with Gemma-4-31B: success (\%), mean $\pm$ sample SD over the same three seeds; GAIA uses seed 17 with the shared snapshot. Qwen-built memories and the recovery controller remain unchanged. Off./FP definitions follow Table~\ref{tab:main}. Avg. uses the six sets shown here; colors follow Table~\ref{tab:main}.}
\label{tab:gemma}
\centering\small\setlength{\tabcolsep}{3.5pt}
\begin{tabular*}{\textwidth}{@{}l@{\extracolsep{\fill}}*{10}{c}@{}}
\toprule
\multirow{2}{*}{Method} & \multirow{2}{*}{ALFWorld} & \multirow{2}{*}{WebShop} & \multirow{2}{*}{CronQ} & \multirow{2}{*}{GAIA} & \multicolumn{2}{c}{ToolMaze-val} & \multicolumn{2}{c}{ToolMaze-test} & \multicolumn{2}{c}{Avg.} \\
\cmidrule(lr){6-7}\cmidrule(lr){8-9}\cmidrule(l){10-11}
& & & & & Off. & FP & Off. & FP & Off. & FP \\
\midrule
ReAct & $95.3\!\pm\!0.4$ & $42.2\!\pm\!0.2$ & $87.3\!\pm\!0.3$ & $47.9$ & $42.3\!\pm\!0.4$ & $42.3\!\pm\!0.4$ & $41.7\!\pm\!0.6$ & $41.7\!\pm\!0.6$ & $59.4$ & $59.4$ \\
Reflexion & $95.6\!\pm\!0.4$ & $42.5\!\pm\!0.3$ & $87.3\!\pm\!0.3$ & \cellcolor{resultsecond}$50.9$ & $42.3\!\pm\!0.4$ & $42.3\!\pm\!0.4$ & $41.7\!\pm\!0.6$ & $41.7\!\pm\!0.6$ & $60.1$ & $60.1$ \\
ExpeL & \cellcolor{resultsecond}$96.4\!\pm\!0.4$ & \cellcolor{resultsecond}$46.2\!\pm\!0.2$ & \cellcolor{resultsecond}$92.6\!\pm\!0.6$ & $49.7$ & $45.3\!\pm\!0.1$ & \cellcolor{resultsecond}$45.3\!\pm\!0.1$ & $46.2\!\pm\!0.4$ & \cellcolor{resultbest}$\mathbf{46.2}\!\pm\!0.4$ & \cellcolor{resultsecond}$62.7$ & \cellcolor{resultsecond}$62.7$ \\
LATS & $83.3\!\pm\!0.2$ & $43.2\!\pm\!0.3$ & $86.9\!\pm\!0.3$ & $48.5$ & \cellcolor{resultbest}$\mathbf{54.1}\!\pm\!0.8$ & $38.8\!\pm\!0.2$ & \cellcolor{resultsecond}$50.9\!\pm\!0.4$ & $36.4\!\pm\!0.3$ & $61.2$ & $56.2$ \\
ReasoningBank & $95.7\!\pm\!0.4$ & $41.5\!\pm\!0.8$ & $92.0\!\pm\!0.2$ & $49.1$ & $43.0\!\pm\!0.0$ & $43.0\!\pm\!0.0$ & $42.8\!\pm\!0.5$ & $42.8\!\pm\!0.5$ & $60.7$ & $60.7$ \\
AgentDebug & $95.4\!\pm\!0.2$ & $42.4\!\pm\!0.5$ & $82.8\!\pm\!0.2$ & $46.1$ & $42.5\!\pm\!0.9$ & $42.5\!\pm\!0.9$ & $39.4\!\pm\!1.2$ & $39.4\!\pm\!1.2$ & $58.1$ & $58.1$ \\
\midrule
\edgar{} & \cellcolor{resultbest}$\mathbf{97.0}\!\pm\!0.2$ & \cellcolor{resultbest}$\mathbf{47.6}\!\pm\!0.2$ & \cellcolor{resultbest}$\mathbf{93.7}\!\pm\!0.1$ & \cellcolor{resultbest}$\mathbf{51.5}$ & \cellcolor{resultsecond}$52.8\!\pm\!0.4$ & 
\cellcolor{resultbest}$\mathbf{45.7}\!\pm\!0.3$ & \cellcolor{resultbest}$\mathbf{55.3}\!\pm\!0.5$ & \cellcolor{resultsecond}$46.1\!\pm\!0.8$ & \cellcolor{resultbest}$\mathbf{66.3}$ & \cellcolor{resultbest}$\mathbf{63.6}$ \\
\bottomrule
\end{tabular*}
\end{table*}

\subsection{Task Completion under Matched Budgets}
\edgar{} achieves the highest macro-average under both scoring views (Table~\ref{tab:main}). It leads on ALFWorld, WebShop, CronQuestions, FRAMES, and both ToolMaze final-path evaluations, and ties LATS on GAIA. Improvements over the strongest baselines are most pronounced on ALFWorld and ToolMaze final paths, with smaller margins on shopping and web research.

\subsection{Transfer across Language-Model Backbones}\label{sec:transfer}
We replace the executor and verifier with Gemma-4-31B while transferring the Qwen-built memories and controller unchanged. \edgar{} retains the highest macro-average under both scoring views and leads on ALFWorld, WebShop, CronQuestions, and GAIA (Table~\ref{tab:gemma}).

\paragraph{Transferring episode experience.}
To assess the contribution of transferred episode experience, we remove it while retaining the Qwen-built recovery-decision memory and controller (Table~\ref{tab:gemma-experience}). Success decreases on all three evaluated sets and under both ToolMaze scoring views, with the largest reduction on CronQuestions. These results show that episode experience collected with Qwen remains useful for recovery with Gemma.

\begin{table}[!t]
\caption{Qwen-built episode experience with Gemma-4-31B, seed 17: success (\%). ToolMaze reports Off. / FP. Both conditions retain the Qwen-built controller and recovery-decision memory. Green/bold: higher; yellow: lower score.}
\label{tab:gemma-experience}
\centering\small\setlength{\tabcolsep}{3pt}
\begin{tabular*}{\columnwidth}{@{}l@{\extracolsep{\fill}}cc@{}}
\toprule
Set & \edgar{} & $-$ episode experience \\
\midrule
CronQuestions & \cellcolor{resultbest}\textbf{93.6} & \cellcolor{resultsecond}87.3 \\
ToolMaze-val & \cellcolor{resultbest}\textbf{52.4 / 46.0} &  \cellcolor{resultsecond}51.2 / 42.2\\
ToolMaze-test & \cellcolor{resultbest}\textbf{54.8 / 45.8} & \cellcolor{resultsecond}52.5 / 45.0 \\
\bottomrule
\end{tabular*}
\end{table}

\subsection{Component and Recovery Analysis}\label{sec:ablation}

\begin{table}[!t]
\caption{Component ablations and memory-matched fixed-scope controls with Qwen3-8B. Component rows report success (\%), mean $\pm$ sample SD over three seeds; fixed controls report three-seed means. Fixed controls retain both memories, priming, verifier, guards, and gates. Colors rank displayed means within each column.}
\label{tab:ablation}
\centering\small\setlength{\tabcolsep}{3pt}
\begin{tabular*}{\columnwidth}{@{}l@{\extracolsep{\fill}}ccc@{}}
\toprule
Variant & ALFWorld & WebShop & CronQ \\
\midrule
\edgar{} & \cellcolor{resultbest}$\mathbf{92.5}\!\pm\!0.2$ & \cellcolor{resultbest}$\mathbf{35.8}\!\pm\!0.8$ & \cellcolor{resultbest}$\mathbf{80.5}\!\pm\!0.1$ \\
$-$ priming & \cellcolor{resultsecond}$91.5\!\pm\!1.5$ & $32.1\!\pm\!1.9$ & $75.0\!\pm\!0.3$ \\
$-$ episode experience & $88.2\!\pm\!2.2$ & $31.4\!\pm\!0.4$ & $64.7\!\pm\!0.5$ \\
Flat history & $91.4\!\pm\!1.5$ & \cellcolor{resultsecond}$33.6\!\pm\!0.7$ & $79.4\!\pm\!0.6$ \\
Rule-ranked scopes & $91.1\!\pm\!1.8$ & $30.7\!\pm\!1.1$ & $79.1\!\pm\!0.2$ \\
\midrule
Fixed: retry latest & $90.4$ & $31.4$ & $78.6$ \\
Fixed: dependency replay & $90.3$ & $29.3$ & $78.3$ \\
Fixed: whole restart & $91.4$ & $28.8$ & $79.1$ \\
Fixed: reflective restart & $90.1$ & $33.5$ & \cellcolor{resultsecond}$79.8$ \\
\bottomrule
\end{tabular*}
\par\smallskip
\begin{tabular*}{\columnwidth}{@{}l@{\extracolsep{\fill}}cccc@{}}
\toprule
\multirow{2}{*}{Variant} & \multicolumn{2}{c}{ToolMaze-val} & \multicolumn{2}{c}{ToolMaze-test} \\
\cmidrule(lr){2-3}\cmidrule(l){4-5}
& Off. & FP & Off. & FP \\
\midrule
\edgar{} & \cellcolor{resultbest}$\mathbf{46.2}\!\pm\!0.6$ & \cellcolor{resultbest}$\mathbf{44.0}\!\pm\!1.4$ & \cellcolor{resultbest}$\mathbf{49.2}\!\pm\!1.3$ & \cellcolor{resultbest}$\mathbf{45.4}\!\pm\!1.4$ \\
$-$ priming & $42.8\!\pm\!1.3$ & $41.5\!\pm\!0.9$ & $40.9\!\pm\!0.5$ & $39.4\!\pm\!0.7$ \\
$-$ episode experience & $43.1\!\pm\!1.2$ & $42.2\!\pm\!1.4$ & $42.7\!\pm\!0.7$ & $41.5\!\pm\!0.5$ \\
Flat history & \cellcolor{resultsecond}$45.9\!\pm\!0.6$ & $43.0\!\pm\!0.7$ & $47.5\!\pm\!1.1$ & $44.6\!\pm\!1.4$ \\
Rule-ranked scopes & $45.8\!\pm\!1.2$ & $41.4\!\pm\!0.9$ & \cellcolor{resultsecond}$48.8\!\pm\!1.7$ & $43.2\!\pm\!0.8$ \\
\midrule
Fixed: retry latest & $44.5$ & \cellcolor{resultsecond}$43.5$ & $48.3$ & \cellcolor{resultsecond}$44.8$ \\
Fixed: dependency replay & $44.5$ & $43.1$ & $48.2$ & $44.6$ \\
Fixed: whole restart & $42.4$ & $30.9$ & $46.8$ & $34.2$ \\
Fixed: reflective restart & $36.0$ & $27.2$ & $43.2$ & $31.4$ \\
\bottomrule
\end{tabular*}
\par\smallskip\begin{minipage}{\columnwidth}\footnotesize
GAIA/FRAMES use seed 17 only and are omitted from the repeated-run panels. Priming is disabled in their adaptive-scope configuration.
\end{minipage}
\end{table}

\begin{figure*}[t]
\centering
\includegraphics[width=.93\textwidth]{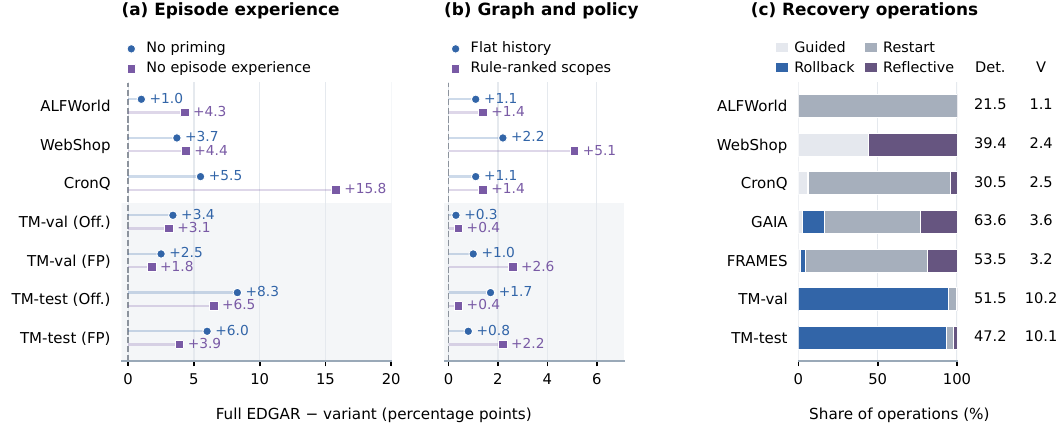}
\caption{Recovery analysis with Qwen3-8B. (a,b) Full \edgar{} minus each variant's reported mean in Table~\ref{tab:ablation}, which gives seed variability. ToolMaze includes official (Off.) and final-path (FP) scores. (c) Shares of applied operations in the recorded adaptive-scope run, seed 17. Det.: episodes with an accepted diagnosis (\%); V: verifier calls per episode.}
\Description{Three panels show experience ablations, graph and policy ablations, and recovery operations by environment. Full \edgar{} exceeds each component ablation in mean success. Restart dominates ALFWorld and CronQuestions; rollback dominates ToolMaze; WebShop mixes guided continuation and reflective restart.}
\label{fig:recovery-analysis}
\end{figure*}

\paragraph{Episode experience.}
Removing \emph{priming} drops solved examples and primer lessons from the initial context. Removing \emph{episode experience} additionally drops solved/failed verifier references, recovery lessons, solved-approach notes, and answer-form options. Both variants retain recovery-decision memory, gates, and answer grounding. Both yield lower mean success than full \edgar{} across the repeated-run sets, with the largest reduction from removing episode experience on CronQuestions (Table~\ref{tab:ablation}; Figure~\ref{fig:recovery-analysis}(a)).

\paragraph{Recovery scope.}
\emph{Rule-ranked scopes} replaces learned ranking with retrieved recovery success rates while retaining the graph and memories. This change lowers mean success across the repeated-run sets, with the largest decrease on WebShop (Figure~\ref{fig:recovery-analysis}(b)).

The memory-matched fixed-scope controls replace only operation selection, retaining both memories, priming, verifier, guards, gates, and the half-budget review. At unflagged reviews, retry-latest and dependency replay continue execution; whole restart and reflective restart apply their respective operation. Adaptive selection achieves higher mean success than every fixed operation across the evaluated sets (Table~\ref{tab:ablation}). The strongest fixed choice varies by environment: whole restart on ALFWorld, reflective restart on WebShop and CronQuestions, and retry-latest on ToolMaze. Appendix~\ref{app:additional} reports fixed-scope controls without experience.

\paragraph{Graph-guided execution.}
\emph{Flat history} replaces dependency edges with a chronological chain for revision and history expansion, retaining the ledger, memories, verifier, and controller. This ablation evaluates the combined contribution of graph-based revision candidates and history expansion. Full \edgar{} achieves higher mean success across the repeated-run sets (Table~\ref{tab:ablation}).

Table~\ref{tab:graph-strata} compares \edgar{} with flat history across task groups. In CronQuestions, the temporal group includes \texttt{before\_after} and \texttt{time\_join} questions, while simple types comprise \texttt{simple\_entity} and \texttt{simple\_time}. The multi-entity group contains questions with at least two linked entities and may overlap with either group. \edgar{} achieves higher success across all reported groups. The web-research gain is larger on FRAMES than on GAIA, while the persistent-corruption subset of ToolMaze shows a smaller gain.

\begin{table}[H]
\caption{\edgar{} versus flat history: success (\%). Offline groups use three seeds; GAIA/FRAMES use seed 17. $n$ counts tasks within each group.}
\label{tab:graph-strata}
\centering\small\setlength{\tabcolsep}{4pt}
\begin{tabular}{@{}lrrr@{}}
\toprule
Group & $n$ & \edgar{} & Flat \\
\midrule
ToolMaze, persistent corruption & 160 & \textbf{30.4} & 29.4 \\
CronQ, before/after + time-join & 229 & 53.3 & 49.9 \\
CronQ, multiple entities & 585 & 77.9 & 75.2 \\
CronQ, simple types & 433 & 90.8 & 85.5 \\
GAIA & 165 & 13.9 & 12.7 \\
FRAMES & 269 & 29.0 & 24.5 \\
\bottomrule
\end{tabular}
\end{table}

The execution audit records rollbacks to both the latest and earlier steps in offline tasks. GAIA and FRAMES additionally demonstrate older-root revisions that retain independent later steps. Adaptive selection achieves higher mean success than forcing the oldest root. Under forced oldest-root selection, dependency-based retention and chronological truncation perform similarly (Table~\ref{tab:upstream}).

\paragraph{Intervention gates.}
Training-development comparisons select the gate family and reopening decisions (Appendix~\ref{app:selection}). Reopening the selected groups improves evaluation success on CronQuestions and WebShop relative to the prior gate configuration (Table~\ref{tab:gate-check}). Transfer to Gemma uses the Qwen gate settings unchanged.

\subsection{Tool Faults and the Final Working Path}\label{sec:toolmaze}
The official ToolMaze judge credits required calls across all recorded branches; final-path scoring evaluates the retained trajectory and answer. With Qwen, LATS leads under official scoring, and \edgar{} leads on both final-path evaluations (Table~\ref{tab:main}). With Gemma, \edgar{} leads on official test success and validation final-path success; LATS leads on official validation success, and ExpeL narrowly leads on test final-path success (Table~\ref{tab:gemma}). LATS shows a larger gap between the two scoring views under both backbones, highlighting the contribution of explored branches to its official results.

\subsection{Intervention Behavior and Cost}\label{sec:analysis}
\begin{figure}[!h]
\centering
\includegraphics[width=\columnwidth]{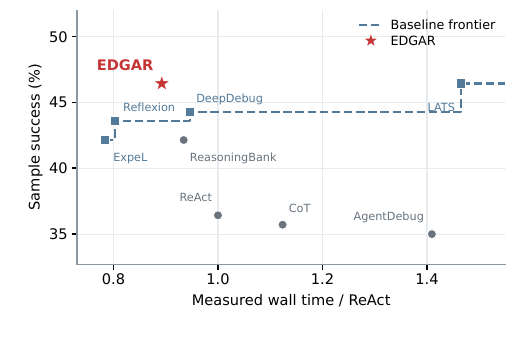}
\caption{Accuracy and measured end-to-end latency on the same sampled Qwen3-8B runs. Both axes weight seven sets equally; wall time is normalized to ReAct. Dashed steps show the baseline frontier; the red star marks \edgar{}. AdaMEM's four-set result is reported separately in Appendix~\ref{app:latency}.}
\Description{A scatter plot compares success and measured relative wall time on the same timing sample. \edgar{} is a red star; the baseline frontier has horizontal and vertical dashed segments.}
\label{fig:efficiency}
\end{figure}

Recovery patterns vary by environment (Figure~\ref{fig:recovery-analysis}(c)). Rollback dominates ToolMaze, restart dominates ALFWorld and CronQuestions, and WebShop combines guided continuation with reflective restart. Figure~\ref{fig:efficiency} compares success and measured end-to-end latency from the same fresh Qwen3-8B runs. \edgar{} matches LATS for the highest success on this sample while requiring less wall time, extending the baseline accuracy--latency frontier. ExpeL and Reflexion provide lower-latency operating points with lower success. Appendix~\ref{app:latency} reports model-call and end-to-end latency, sampling details, and serving conditions.

\subsection{Case Studies: Local Repair and Experience-Guided Restart}\label{sec:case-repair}
We examine one case each from ToolMaze-test and ALFWorld, both using Qwen3-8B with seed 17.

\paragraph{Local repair.}
ToolMaze-test \#317 requires four subtasks followed by a stock sale. Both agents issue the correct sell request and receive a corrupted receipt (Table~\ref{tab:case-receipt}).

\begin{table}[H]
\caption{Local repair of a corrupted tool receipt in ToolMaze-test \#317.}
\label{tab:case-receipt}
\centering\small\setlength{\tabcolsep}{6pt}
\begin{tabularx}{\columnwidth}{@{}lX@{}}
\toprule
Stage & Action or evidence \\
\midrule
Steps 1--4 & Get AAPL quote, get BTC price, analyze text, back up reports. \\
Step 5 & \texttt{SELL} 10 \texttt{AAPL} shares at $170.25$. \\
Tool reply & \texttt{BUY} $-12$ \texttt{MSFT} shares at $169.25$. \\
\midrule
Verifier & The receipt's action and ticker conflict with the requested sale. \\
Recovery & Retain steps 1--4; discard the faulty receipt and retry the same call. \\
New reply & \texttt{SELL} 10 \texttt{AAPL} shares at $170.25$; the final task succeeds. \\
\bottomrule
\end{tabularx}
\end{table}

ReAct accepts the receipt and reports success, failing the task. \edgar{} selects local rollback and retries with a recovery note grounded in the requested sale and a solved stock-sale example. The repair preserves the four completed subtasks.

\paragraph{Experience-guided restart.}
ALFWorld \#54 asks for a clean cloth in a drawer. ReAct takes a towel, loops, and exhausts its model budget. \edgar{} identifies the missing cloth and restarts with retained search discoveries and a retrieved procedure (Table~\ref{tab:case-restart}).

\begin{table}[H]
\caption{Experience-guided restart in ALFWorld \#54.}
\label{tab:case-restart}
\centering\small\setlength{\tabcolsep}{6pt}
\begin{tabularx}{\columnwidth}{@{}lX@{}}
\toprule
Stage & Action or evidence \\
\midrule
Detection & At step 16, the verifier identifies the missing cloth. \\
Recovery & Restart execution; retain search discoveries in the ledger. \\
Guidance & The note marks \texttt{countertop 2} as unvisited. A solved episode supplies the procedure: take a cloth, clean it at a sink, and place it in an open drawer. \\
Outcome & Find \texttt{cloth 4}, clean it at \texttt{sinkbasin 1}, and place it in \texttt{drawer 1}; complete the task in seven actions after restart. \\
\bottomrule
\end{tabularx}
\end{table}

The ledger preserves exploration history across the restart, and the solved episode provides an action sequence that the executor adapts to the current objects and locations.

%% file: sections/06-conclusion.tex
\section{Conclusion}
We presented \edgar{}, which connects experience-grounded diagnosis to adaptive execution revision with a frozen language model. The dependency graph supplies revision candidates and relevant history, and a persistent ledger preserves gathered knowledge. Episode experience improves task completion, and adaptive scope selection achieves higher mean success than fixed operations with the same experience. The Qwen-built memories and controller transfer to Gemma, and the measured-runtime study places \edgar{} on the evaluated accuracy--latency frontier. ToolMaze's two scoring views further characterize completion across explored branches and within the retained execution. Future work includes extending dependency extraction to richer tool interfaces and supporting recovery for live transactions through service-specific restoration and user authorization.

%% file: sections/appendix.tex
\section{Experimental Protocol}\label{app:setup}
\paragraph{Benchmarks and endpoints.}
Table~\ref{tab:data} covers six benchmarks and seven sets. Endpoints are WebShop purchase reward 1~\cite{yao2022webshop}, CronQuestions hits@1~\cite{saxena2021cronquestions}, GAIA's official scorer~\cite{mialon2024gaia}, FRAMES numeric/text matching~\cite{krishna2025frames}, and ALFWorld environment success~\cite{shridhar2021alfworld}. ToolMaze~\cite{toolmaze2026} uses its official judge across no perturbation (P0), explicit transient/persistent faults (P1/P2), and silent transient/persistent corruption (P3/P4).

\begin{table}[H]
\caption{Evaluation size and per-episode budgets. Training counts are original collection entries used to build recovery artifacts; events are controller decision events. GAIA and FRAMES share the FRAMES training pool.}
\label{tab:data}
\small\setlength{\tabcolsep}{3pt}
\begin{tabular}{@{}lrrrr@{}}
\toprule
Set & Eval. & Train & Events & LLM/tools \\
\midrule
ALFWorld & 274 & 2,500 & 1,097 & 101/100 \\
WebShop & 500 & 700 & 384 & 101/100 \\
CronQuestions & 1,000 & 1,915 & 1,688 & 64/64 \\
GAIA (validation) & 165 & \multirow{2}{*}{300} & \multirow{2}{*}{194} & 101/100 \\
FRAMES (test) & 269 & & & 101/100 \\
ToolMaze-val/test & 400/400 & 600 & 300 & 64/64 \\
\bottomrule
\end{tabular}
\end{table}

\paragraph{Executor, selection, and repetition.}
Qwen3-8B~\cite{qwen3} uses vLLM~\cite{kwon2023vllm}, non-thinking mode, and temperature 0. Methods share interfaces, admission checks, compaction, and scoring. Gemma-4-31B-IT (revision \texttt{842da379}) retains Qwen-built artifacts. Diagnosis, reflection, and discarded work consume the episode budget. Stateful restoration counts as one logical tool call; measured wall time includes its execution.

Memories are frozen and exclude the current task hash. Appendix~\ref{app:selection} specifies development selection. Offline sets use seeds 17/29/43 and report means and sample SD. GAIA/FRAMES use seed 17 with shared per-task tool caches: repeated actions reuse responses; new actions fetch live results. Gemma omits FRAMES. Macro-averages equally weight dataset means, counting each ToolMaze split separately.

\section{Execution and Recovery Details}
\subsection{Shared Executor}\label{app:executor}
Qwen3-8B (revision \texttt{b968826d}) uses a 16,384-token context and per-case seeds. Responses contain a thought and typed tool action, or an ALFWorld/WebShop command. Invalid actions receive a rejection and narrower choices; four consecutive invalid replies terminate an ordinary episode or trigger answer-only generation. A tabu list blocks repeated action--observation pairs.

Prompts retain the latest complete eight-step block and partial block, 60 condensed older steps, and three expanded dependency steps. Four compaction levels target 11,500 tokens. Recovery notes persist for eight steps. ALFWorld/WebShop/GAIA/FRAMES allow 101 model calls, 100 tool calls, and 1,654,784/51,712 input/output tokens; CronQuestions/ToolMaze allow 64/64 calls and 1,048,576/65,536 tokens. Admission reserves 16,384 input tokens and the output maximum per call; invalid replies are charged.

\subsection{Dependency Extraction and Ledger}\label{app:graph}
\textbf{ALFWorld:} state reads link to the latest location, inventory, receptacle, or object-state writer; entities link to their observed provenance. \textbf{WebShop:} clicks link to observations exposing product IDs, options to products, purchases to both, and navigation to its preceding step; searches have no predecessor. Ledgers preserve discovered contents, ineffective actions, searches, and product information; mutable state follows the retained branch.

\textbf{GAIA/FRAMES:} browsing links to the observation exposing the URL; calculation and answer actions link to up to three recent steps containing a multi-digit number or question keyword; pagination links to the preceding page. The ledger retains 14 summary lines over 40 steps. \textbf{CronQuestions/ToolMaze:} scalar arguments link to the latest earlier observation containing that value. Stateless recovery removes the forward dependency closure. Stateful recovery resets and replays the retained prefix, checking restored state fingerprints.

\subsection{Triggers and Precision Guards}\label{app:triggers}
Pre-commit checks cover WebShop purchases, ToolMaze answers, and unsupported research answers or form mismatches; they require six model calls left. Research checks repeated pending actions. ALFWorld loops mean two no-effect observations in three steps or three identical pairs in ten; ToolMaze uses three identical pairs in six. WebShop checks repeated actions or navigation. ALFWorld stagnation means eight steps without a new observation. Tool triggers cover research failures (two in three calls) or empty search, two failures of a ToolMaze tool, and ToolMaze output-coherence checks. Milestones occur at 12/20 actions in WebShop, 20/40 in CronQuestions, and 15/30/45/60 in GAIA/FRAMES. A half-budget review requires the current attempt to consume a quarter of the total budget.

Cooldowns are five steps, or one for ToolMaze output checks. One after-step trigger fires, prioritizing the progress review. Ordinary limits are eight verifier calls (24 on ToolMaze) and three interventions; progress reviews are exempt. Form repairs have a separate limit of two.

The verifier returns constrained JSON (448 output tokens) with class, cited step, requirement, alternative, and confidence; it sees actions and observations without executor thoughts. Guards reject negative, malformed, low-confidence, ungrounded, or unactionable diagnoses. Grounding requires a shared token of at least four characters. Loop diagnoses require a loop trigger; research answer rewrites require a substantive action except for form repair. ToolMaze abort guidance requires two earlier tool failures. Progress reviews relax unfinished-task and actionability checks.

\section{Training Artifacts and Configuration}\label{app:training}
\paragraph{Memory and lessons.}
Solved/failed episode counts are 2,276/531 (ALFWorld), 256/543 (WebShop), 1,484/865 (CronQuestions), 121/211 (GAIA/FRAMES), and 299/414 (ToolMaze). Each task contributes its shortest successful probe/branch and failed probe when available; WebShop requires reward 1. Records contain at most 24 steps, 110 characters per observation, and 2,400 total. BM25Plus uses $k_1=1.5$, $b=0.75$, $\delta=1$. Verifier references contain 1,400 characters (700 at compaction level 2; omitted at level 3); recovery notes include 700 characters of the solved approach.

Lessons pair failed probes with successful recoveries. Generation uses seed 17, 256 output tokens, and a 40-word limit, filtering entity IDs. Retained lesson counts are 307/99/333/32/113 in the environment order above. Retrieval excludes the current task and duplicate lessons. ALFWorld uses two lessons at verification/recovery and three in priming. Solved priming examples contain at most 1,500 characters. Form checks distinguish entity, number, range, text, and empty answers with singular/plural cardinality.

\paragraph{Controller configuration and optimization.}
Recovery-decision retrieval returns up to 12 records. The failure-class belief combines the verifier's class indicator and retrieved class weights with coefficients 0.6 and 0.4, respectively. The actor uses a 29-dimensional state and 15 candidate features. Depth buckets are near ($\leq 2$), middle ($>2$ and $\leq 8$), and far ($>8$).

The actor and critic are tanh MLPs with dimensions $44\!\rightarrow\!64\!\rightarrow\!64\!\rightarrow\!1$ and $29\!\rightarrow\!64\!\rightarrow\!1$, respectively. Training events require a recorded $\stoprec$ outcome and at least three candidate outcomes. The cost coefficient in Eq.~\eqref{eq:reward} is fixed at $\lambda_{\mathrm{cost}}=0.1/101$ across all environments. Actor training uses memory-feature dropout at a rate of 0.3.

PPO uses Adam with a learning rate of $10^{-3}$, clipping parameter 0.2, entropy and value coefficients 0.01 and 0.5, gradient-norm limit 0.5, four epochs, and batch size 64. The discount factor and GAE parameter are 0.99 and 0.95, respectively. $\stoprec$ is masked during policy training. Task-grouped five-fold evaluation compares joint and environment-only training at 100, 200, and 400 iterations; the training pool and iteration count are selected by out-of-fold mean outcome.

\paragraph{Experience options.}\label{app:experience-options}
Priming uses 1/2/2/1/0 solved examples for ALFWorld/WebShop/CronQuestions/ToolMaze/GAIA--FRAMES. All use solved/failed verifier references and solved recovery approaches. Lessons are active on ALFWorld and answer-form checks on CronQuestions.

Answer-form statistics group training answers by kind and cardinality. A proposed answer can be withheld when its group contains at least 20 training observations and has a success rate below 0.05. This rule can withhold an answer at most twice per episode.

\subsection{Development Selection}\label{app:selection}
\paragraph{Experience options.}
Seed-17 training-development success selects the priming, lesson, and answer-form options above, preferring simpler variants at ties. A further 200 CronQuestions development tasks resolve its priming choice. ToolMaze development originals overlap the experience pool under different perturbations; its validation/test originals remain separate. Research development uses 56 FRAMES training tasks from the experience pool. These runs used the earlier runner with transport retries. Gemma retains the Qwen-selected options and frozen artifacts.

\paragraph{Gate selection.}
First, a trigger group closes if it has at least 20 out-of-fold training events and the one-sided 95\% bootstrap upper bound on its mean recovery gain is below zero (5,000 resamples). Of 25 groups, only WebShop's milestone group closes: 34 events, mean gain $-0.148$, upper bound $-0.041$.

Second, training-development success selects among bootstrap gates (G0), scheduled reviews only (G1), G0 with duplicate-action checks closed (G2), and G2 with tool checks also closed (G3). Third, a further development comparison selects between those gates and reopening all groups. CronQuestions and WebShop reopen; research retains its gates (Table~\ref{tab:gate-family}). ALFWorld and ToolMaze already have no closed groups. Gemma retains these Qwen-selected settings.

\begin{table}[H]
\caption{Gate selection: training-development successes, with selected settings in bold. Research uses FRAMES training tasks. \na: not evaluated separately.}
\label{tab:gate-family}\label{tab:gate-reopen}
\centering\small\setlength{\tabcolsep}{4pt}
\begin{tabular}{@{}lrrrrr@{}}
\toprule
Environment & $n$ & G0 & G1 & G2 & G3 \\
\midrule
ALFWorld & 300 & \textbf{266} & 262 & \na & \na \\
WebShop & 300 & \textbf{86} & 69 & \na & \na \\
CronQuestions & 500 & 303 & \textbf{306} & 292 & 296 \\
GAIA family & 300 & 88 & 91 & \textbf{100} & 86 \\
ToolMaze & 300 & \textbf{114} & 92 & \na & 91 \\
\midrule
Reopening check & $n$ & \multicolumn{2}{c}{Prior gates} & \multicolumn{2}{c}{Open} \\
\midrule
CronQuestions & 300 & \multicolumn{2}{c}{185} & \multicolumn{2}{c}{\textbf{190}} \\
WebShop & 300 & \multicolumn{2}{c}{90} & \multicolumn{2}{c}{\textbf{92}} \\
Research & 104 & \multicolumn{2}{c}{\textbf{39}} & \multicolumn{2}{c}{34} \\
\bottomrule
\end{tabular}
\end{table}

\paragraph{Recovery configuration.}
Adaptive scope chooses among guidance, rollback, restart, and reflective restart; guided-only recovery supplies guidance at accepted diagnoses and abstains at unflagged reviews. Component ablations and memory-matched controls examine adaptive scope.

\paragraph{Held-out gate check.}
Reopened gates achieve higher evaluation success on CronQuestions and WebShop (Table~\ref{tab:gate-check}). This check follows training-development selection.

\begin{table}[H]
\caption{Gate comparison on evaluation tasks: three-seed mean success (\%).}
\label{tab:gate-check}
\centering\small\setlength{\tabcolsep}{5pt}
\begin{tabular}{@{}lrr@{}}
\toprule
Dataset & Reopened & Prior gates \\
\midrule
CronQuestions & \textbf{80.5} & 71.2 \\
WebShop & \textbf{35.8} & 28.0 \\
\bottomrule
\end{tabular}
\end{table}

\section{Baseline Adaptations}\label{app:baselines}
\textbf{ReAct} uses the shared executor. \textbf{Reflexion} allows $\min(50,B_{\mathrm{tool}}/2)$ steps in its first trial, then a 384-token reflection and a second trial if the first exhausts its steps; submitted answers end the episode.

\textbf{ExpeL} builds up to 20 insights from 40 failed/successful pairs and ten success batches, retrieves two BM25 trajectories, and makes one attempt. Retained insights number 3/9/20/17/4 for ALFWorld/WebShop/CronQuestions/GAIA/ToolMaze. \textbf{ReasoningBank} extracts up to three items per training trajectory (600 trajectories; 300 for GAIA), with frozen memory and Qwen3-Embedding-0.6B top-1 retrieval.

\textbf{LATS} uses UCT coefficient 1, three children, values 1--10 (default 0.3), depth 15, and up to two reflections. It executes the best-valued irreversible commit at the end. \textbf{AgentDebug} uses 640-token attribution, restoration before the cited step, and at most five repair rounds. \textbf{DeepDebug} uses AgentDebugX's initial attempt (24-step limit), Judge, and one repair, without memory or ground truth.

\textbf{CoT} adds step-by-step prompting. \textbf{ToT} uses breadth-first proposals, two per node, voting, and one retained candidate. \textbf{GoT} uses Generate(3), Score, KeepBest(2), Aggregate, Score. Both use four calls per action. \textbf{LightWM} allows six executor steps per subtask. \textbf{AdaMEM} uses LOW, Qwen3-Embedding-4B, top-1 retrieval, strategy retention after malformed refresh, and shared action rejection. Its training pool contains 7,250 ALFWorld rows from 2,276 tasks and 394 WebShop rows from 256 tasks.

\section{Evaluation Records and Protocol Details}\label{app:disclosures}
\paragraph{Web tools and cache.}
Search returns eight Yahoo results via \texttt{ddgs}; browsing excludes GAIA dataset/leaderboard pages and caps pages at 12,000 characters. Attachments use hash checks and text/OCR/ASR tools. \edgar{}, its ablations, ReasoningBank, and AgentDebug populated task caches; other runs use digest-checked copies with recorded seeding and append new-action responses.

\paragraph{Scoring and corrections.}
CronQuestions controls share corrected list grounding; CoT/AdaMEM retain shared rejection and upstream refresh behavior. AgentDebug stops using public WebShop observations; reward is used only for scoring. ToolMaze final-path scoring supplements its official endpoint.

\paragraph{Replay and retries.}
The audit covers 4,755,494 returned requests and 213,906 completed records. All completed records pass seal checks and raw-to-replay equality, excluding runtime and transport fields; none contains a transport retry. Infrastructure failures produced 237 archived reset entries (193 automatic and 44 manual), and all reset cases completed. Of 45,382 earlier arm records, all pass seal checks and 45,375 replay exactly. Seven lack a cached response needed for replay, including two memory-free ALFWorld controls (seed 17, task 122). Those observed outcomes remain in the reported results and are distinguished from replay-verified records.


\section{Measured Runtime}\label{app:latency}
Each full-coverage method runs the same 120 sampled tasks with seed 17: 20 from each of ALFWorld, WebShop, CronQuestions, and the two ToolMaze splits, plus 10 each from GAIA and FRAMES. The complete timing campaign contains 1,160 episodes, including partial-coverage methods and an additional recovery configuration. Table~\ref{tab:measured-runtime} reports adaptive-scope \edgar{}.

Each H100-backed Qwen3-8B server runs one episode at a time with the main experiment's vLLM settings. Methods have separate call caches; web runs use empty tool caches and live search. Model time sums call latencies; wall time spans episode start through record sealing. Success and latency use the same episodes and equally weight datasets.

\begin{table}[H]
\caption{Measured runtime on the timing sample. Success (\%) and mean seconds use seven sets, except AdaMEM (four). Wall ratio divides each method's macro-mean by ReAct's on the same sets.}
\label{tab:measured-runtime}
\centering\small\setlength{\tabcolsep}{3pt}
\begin{tabular}{@{}lrrrr@{}}
\toprule
Method & Success & Model & Wall & Ratio \\
\midrule
ReAct & $36.4$ & $53.3$ & $71.8$ & $1.00\times$ \\
Reflexion & $43.6$ & $39.9$ & $57.7$ & $0.80\times$ \\
CoT & $35.7$ & $55.0$ & $80.7$ & $1.12\times$ \\
ExpeL & $42.1$ & $38.2$ & $56.3$ & $0.78\times$ \\
LATS & $46.4$ & $89.4$ & $105.3$ & $1.47\times$ \\
ReasoningBank & $42.1$ & $44.0$ & $67.1$ & $0.93\times$ \\
AgentDebug & $35.0$ & $82.1$ & $101.2$ & $1.41\times$ \\
DeepDebug & $44.3$ & $43.1$ & $68.0$ & $0.95\times$ \\
\edgar{} & $46.4$ & $43.2$ & $64.1$ & $0.89\times$ \\
AdaMEM (4 sets) & $26.2$ & $46.6$ & $92.7$ & $0.84\times$ \\
\bottomrule
\end{tabular}
\end{table}

GPUs were power-capped and sustained elevated temperatures. Model time was $2.1$--$2.4\times$ an earlier token-based estimate, whose predictive $R^2$ here was $0.465$. Ratios describe this serving campaign; absolute times depend on these conditions. The timing sample is separate from the full benchmark evaluation.

\section{Additional Recovery Controls}\label{app:additional}
\paragraph{Controls without experience.}
Table~\ref{tab:memory-free} evaluates fixed operations without either memory or the controller, acting on accepted diagnoses. The controls in Table~\ref{tab:ablation} retain experience and progress reviews.

\begin{table}[H]
\caption{Fixed-scope controls without experience: three-seed mean success (\%). ToolMaze cells report Off./FP.}
\label{tab:memory-free}
\centering\footnotesize\setlength{\tabcolsep}{2.3pt}
\begin{tabular}{@{}lrrrrr@{}}
\toprule
Operation & ALF & Web & CronQ & TM-val & TM-test \\
\midrule
Retry latest & 84.3 & 29.9 & 59.9 & 44.8/42.1 & 41.6/40.5 \\
Dependency replay & 84.1 & 29.6 & 60.1 & 44.8/43.2 & 41.7/40.6 \\
Whole restart & 86.6 & 27.5 & 64.1 & 42.3/30.8 & 41.8/28.4 \\
Reflective restart & 84.9 & 30.9 & 61.8 & 37.5/30.3 & 36.3/29.5 \\
\bottomrule
\end{tabular}
\end{table}

\paragraph{Graph use during execution.}
Graph roots differ from chronological candidates at 68\% of flagged detections; prompt-cache inspection finds older dependency expansion in 19\% of offline episodes (seeds 29/43). Across 7,722 offline episodes, 1,379 applied rollback operations targeted the most recent executed step, removing that step from the working trajectory before execution continued, while 1,238 cases rolled back to earlier steps. Across 434 GAIA/FRAMES episodes, 18 use an older root and 17 retain independent later steps. The controller selects interventions using these graph-conditioned candidates and execution context.

\paragraph{Forcing an upstream root.}
Two controls force the oldest offered dependency root, otherwise retaining the learned policy. Keep retains independent later steps; Chrono removes all later steps. Across three seeds and 10,800 runs, their success rates are close and below adaptive selection (Table~\ref{tab:upstream}). The forced rule activates in 654 CronQuestions, 372 ToolMaze-val, and 327 ToolMaze-test runs per control. Keep retains independent steps in 151, 54, and 60 runs, respectively. Broader revision therefore benefits from selective application.

\begin{table}[H]
\caption{Forced upstream-root controls: three-seed mean success (\%). ToolMaze reports Off./FP.}
\label{tab:upstream}
\centering\small\setlength{\tabcolsep}{4pt}
\begin{tabular}{@{}lrrr@{}}
\toprule
Control & CronQ & TM-val & TM-test \\
\midrule
Upstream, Keep & 79.1 & 43.8/37.9 & 47.4/40.1 \\
Upstream, Chrono & 79.0 & 43.8/37.8 & 47.4/40.1 \\
\bottomrule
\end{tabular}
\end{table}

\section{Discussion and Ethical Considerations}\label{app:discussion}

\paragraph{Execution scope.}
\edgar{} constructs dependencies with environment-specific rules and grounds verification in the task, execution history, ledger, and retrieved experience. Detection depends on available evidence; new tool interfaces require corresponding extraction and recovery rules.

\paragraph{Evaluation setting.}
The evaluation covers resettable simulators and editable research contexts. Shared web caches stabilize repeated responses; new actions can encounter live-web changes. The fresh-run study measures costs with live web requests.

\paragraph{Ethical considerations.}
Experiments use benchmark environments and task-provided attachments, with simulated shopping actions. Live deployment requires user authorization, support for restoring service state, and handling of external side effects.

%% file: main.bbl

\begin{thebibliography}{34}


\ifx \showCODEN    \undefined \def \showCODEN     #1{\unskip}     \fi
\ifx \showISBNx    \undefined \def \showISBNx     #1{\unskip}     \fi
\ifx \showISBNxiii \undefined \def \showISBNxiii  #1{\unskip}     \fi
\ifx \showISSN     \undefined \def \showISSN      #1{\unskip}     \fi
\ifx \showLCCN     \undefined \def \showLCCN      #1{\unskip}     \fi
\ifx \shownote     \undefined \def \shownote      #1{#1}          \fi
\ifx \showarticletitle \undefined \def \showarticletitle #1{#1}   \fi
\ifx \showURL      \undefined \def \showURL       {\relax}        \fi
\providecommand\bibfield[2]{#2}
\providecommand\bibinfo[2]{#2}
\providecommand\natexlab[1]{#1}
\providecommand\showeprint[2][]{arXiv:#2}

\bibitem[Besta et~al\mbox{.}(2024)]%
        {besta2024got}
\bibfield{author}{\bibinfo{person}{Maciej Besta} {et~al\mbox{.}}} \bibinfo{year}{2024}\natexlab{}.
\newblock \showarticletitle{Graph of Thoughts: Solving Elaborate Problems with Large Language Models}. In \bibinfo{booktitle}{\emph{AAAI Conference on Artificial Intelligence}}.
\newblock


\bibitem[Deng et~al\mbox{.}(2023)]%
        {deng2023mind2web}
\bibfield{author}{\bibinfo{person}{Xiang Deng}, \bibinfo{person}{Yu Gu}, \bibinfo{person}{Boyuan Zheng}, \bibinfo{person}{Shijie Chen}, \bibinfo{person}{Samuel Stevens}, \bibinfo{person}{Boshi Wang}, \bibinfo{person}{Huan Sun}, {and} \bibinfo{person}{Yu Su}.} \bibinfo{year}{2023}\natexlab{}.
\newblock \showarticletitle{{Mind2Web}: Towards a Generalist Agent for the Web}. In \bibinfo{booktitle}{\emph{Advances in Neural Information Processing Systems (NeurIPS), Datasets and Benchmarks Track}}.
\newblock


\bibitem[Feng et~al\mbox{.}(2026)]%
        {expgraph2026}
\bibfield{author}{\bibinfo{person}{Tao Feng}, \bibinfo{person}{Chongrui Ye}, \bibinfo{person}{Tianyang Luo}, \bibinfo{person}{Jingjun Xu}, \bibinfo{person}{Xueqiang Xu}, \bibinfo{person}{Haozhen Zhang}, \bibinfo{person}{Zhigang Hua}, \bibinfo{person}{Yan Xie}, \bibinfo{person}{Shuang Yang}, \bibinfo{person}{Ge Liu}, {and} \bibinfo{person}{Jiaxuan You}.} \bibinfo{year}{2026}\natexlab{}.
\newblock \bibinfo{title}{{ExpGraph}: Model-Agnostic Experience Learning with Graph-Structured Memory for {LLM} Agents}.
\newblock
\urldef\tempurl%
\url{https://arxiv.org/abs/2605.30712v1}
\showURL{%
\tempurl}
\newblock
\shownote{arXiv:2605.30712v1}.


\bibitem[Kim et~al\mbox{.}(2024)]%
        {kim2024llmcompiler}
\bibfield{author}{\bibinfo{person}{Sehoon Kim}, \bibinfo{person}{Suhong Moon}, \bibinfo{person}{Ryan Tabrizi}, \bibinfo{person}{Nicholas Lee}, \bibinfo{person}{Michael~W. Mahoney}, \bibinfo{person}{Kurt Keutzer}, {and} \bibinfo{person}{Amir Gholami}.} \bibinfo{year}{2024}\natexlab{}.
\newblock \showarticletitle{An {LLM} Compiler for Parallel Function Calling}. In \bibinfo{booktitle}{\emph{Proceedings of the 41st International Conference on Machine Learning}} \emph{(\bibinfo{series}{Proceedings of Machine Learning Research}, Vol.~\bibinfo{volume}{235})}. \bibinfo{pages}{24370--24391}.
\newblock
\urldef\tempurl%
\url{https://proceedings.mlr.press/v235/kim24y.html}
\showURL{%
\tempurl}


\bibitem[Krishna et~al\mbox{.}(2025)]%
        {krishna2025frames}
\bibfield{author}{\bibinfo{person}{Satyapriya Krishna}, \bibinfo{person}{Kalpesh Krishna}, \bibinfo{person}{Anhad Mohananey}, \bibinfo{person}{Steven Schwarcz}, \bibinfo{person}{Adam Stambler}, \bibinfo{person}{Shyam Upadhyay}, {and} \bibinfo{person}{Manaal Faruqui}.} \bibinfo{year}{2025}\natexlab{}.
\newblock \showarticletitle{Fact, Fetch, and Reason: A Unified Evaluation of Retrieval-Augmented Generation}. In \bibinfo{booktitle}{\emph{Proceedings of NAACL}}.
\newblock


\bibitem[Kwon et~al\mbox{.}(2023)]%
        {kwon2023vllm}
\bibfield{author}{\bibinfo{person}{Woosuk Kwon}, \bibinfo{person}{Zhuohan Li}, \bibinfo{person}{Siyuan Zhuang}, \bibinfo{person}{Ying Sheng}, \bibinfo{person}{Lianmin Zheng}, \bibinfo{person}{Cody~Hao Yu}, \bibinfo{person}{Joseph~E. Gonzalez}, \bibinfo{person}{Hao Zhang}, {and} \bibinfo{person}{Ion Stoica}.} \bibinfo{year}{2023}\natexlab{}.
\newblock \showarticletitle{Efficient Memory Management for Large Language Model Serving with PagedAttention}. In \bibinfo{booktitle}{\emph{ACM Symposium on Operating Systems Principles (SOSP)}}.
\newblock


\bibitem[Madaan et~al\mbox{.}(2023)]%
        {madaan2023selfrefine}
\bibfield{author}{\bibinfo{person}{Aman Madaan} {et~al\mbox{.}}} \bibinfo{year}{2023}\natexlab{}.
\newblock \showarticletitle{Self-Refine: Iterative Refinement with Self-Feedback}. In \bibinfo{booktitle}{\emph{Advances in Neural Information Processing Systems (NeurIPS)}}.
\newblock


\bibitem[Mialon et~al\mbox{.}(2024)]%
        {mialon2024gaia}
\bibfield{author}{\bibinfo{person}{Gr{\'e}goire Mialon}, \bibinfo{person}{Cl{\'e}mentine Fourrier}, \bibinfo{person}{Craig Swift}, \bibinfo{person}{Thomas Wolf}, \bibinfo{person}{Yann LeCun}, {and} \bibinfo{person}{Thomas Scialom}.} \bibinfo{year}{2024}\natexlab{}.
\newblock \showarticletitle{GAIA: a benchmark for General AI Assistants}. In \bibinfo{booktitle}{\emph{International Conference on Learning Representations (ICLR)}}.
\newblock


\bibitem[Nakano et~al\mbox{.}(2021)]%
        {nakano2021webgpt}
\bibfield{author}{\bibinfo{person}{Reiichiro Nakano} {et~al\mbox{.}}} \bibinfo{year}{2021}\natexlab{}.
\newblock \bibinfo{title}{{WebGPT}: Browser-assisted Question-answering with Human Feedback}.
\newblock
\newblock
\shownote{arXiv:2112.09332}.


\bibitem[Ouyang et~al\mbox{.}(2026)]%
        {ouyang2026reasoningbank}
\bibfield{author}{\bibinfo{person}{Siru Ouyang}, \bibinfo{person}{Jun Yan}, \bibinfo{person}{I-Hung Hsu}, \bibinfo{person}{Yanfei Chen}, \bibinfo{person}{Ke Jiang}, \bibinfo{person}{Zifeng Wang}, \bibinfo{person}{Rujun Han}, \bibinfo{person}{Long~T. Le}, \bibinfo{person}{Samira Daruki}, \bibinfo{person}{Xiangru Tang}, \bibinfo{person}{Vishy Tirumalashetty}, \bibinfo{person}{George Lee}, \bibinfo{person}{Mahsan Rofouei}, \bibinfo{person}{Hangfei Lin}, \bibinfo{person}{Jiawei Han}, \bibinfo{person}{Chen-Yu Lee}, {and} \bibinfo{person}{Tomas Pfister}.} \bibinfo{year}{2026}\natexlab{}.
\newblock \showarticletitle{ReasoningBank: Scaling Agent Self-Evolving with Reasoning Memory}. In \bibinfo{booktitle}{\emph{International Conference on Learning Representations (ICLR)}}.
\newblock
\urldef\tempurl%
\url{https://arxiv.org/abs/2509.25140}
\showURL{%
\tempurl}
\newblock
\shownote{arXiv:2509.25140}.


\bibitem[Qin et~al\mbox{.}(2024)]%
        {qin2024toolllm}
\bibfield{author}{\bibinfo{person}{Yujia Qin} {et~al\mbox{.}}} \bibinfo{year}{2024}\natexlab{}.
\newblock \showarticletitle{{ToolLLM}: Facilitating Large Language Models to Master 16000+ Real-world {API}s}. In \bibinfo{booktitle}{\emph{International Conference on Learning Representations (ICLR)}}.
\newblock


\bibitem[{Qwen Team}(2025)]%
        {qwen3}
\bibfield{author}{\bibinfo{person}{{Qwen Team}}.} \bibinfo{year}{2025}\natexlab{}.
\newblock \bibinfo{title}{Qwen3 Technical Report}.
\newblock
\newblock
\shownote{arXiv:2505.09388}.


\bibitem[Saxena et~al\mbox{.}(2021)]%
        {saxena2021cronquestions}
\bibfield{author}{\bibinfo{person}{Apoorv Saxena}, \bibinfo{person}{Soumen Chakrabarti}, {and} \bibinfo{person}{Partha Talukdar}.} \bibinfo{year}{2021}\natexlab{}.
\newblock \showarticletitle{Question Answering Over Temporal Knowledge Graphs}. In \bibinfo{booktitle}{\emph{Proceedings of ACL}}.
\newblock


\bibitem[Schulman et~al\mbox{.}(2017)]%
        {schulman2017ppo}
\bibfield{author}{\bibinfo{person}{John Schulman}, \bibinfo{person}{Filip Wolski}, \bibinfo{person}{Prafulla Dhariwal}, \bibinfo{person}{Alec Radford}, {and} \bibinfo{person}{Oleg Klimov}.} \bibinfo{year}{2017}\natexlab{}.
\newblock \bibinfo{title}{Proximal Policy Optimization Algorithms}.
\newblock
\newblock
\shownote{arXiv:1707.06347}.


\bibitem[Shinn et~al\mbox{.}(2023)]%
        {shinn2023reflexion}
\bibfield{author}{\bibinfo{person}{Noah Shinn}, \bibinfo{person}{Federico Cassano}, \bibinfo{person}{Ashwin Gopinath}, \bibinfo{person}{Karthik Narasimhan}, {and} \bibinfo{person}{Shunyu Yao}.} \bibinfo{year}{2023}\natexlab{}.
\newblock \showarticletitle{Reflexion: Language Agents with Verbal Reinforcement Learning}. In \bibinfo{booktitle}{\emph{Advances in Neural Information Processing Systems (NeurIPS)}}.
\newblock


\bibitem[Shridhar et~al\mbox{.}(2021)]%
        {shridhar2021alfworld}
\bibfield{author}{\bibinfo{person}{Mohit Shridhar}, \bibinfo{person}{Xingdi Yuan}, \bibinfo{person}{Marc-Alexandre C{\^o}t{\'e}}, \bibinfo{person}{Yonatan Bisk}, \bibinfo{person}{Adam Trischler}, {and} \bibinfo{person}{Matthew Hausknecht}.} \bibinfo{year}{2021}\natexlab{}.
\newblock \showarticletitle{ALFWorld: Aligning Text and Embodied Environments for Interactive Learning}. In \bibinfo{booktitle}{\emph{International Conference on Learning Representations (ICLR)}}.
\newblock


\bibitem[Wang et~al\mbox{.}(2026)]%
        {lightwm2026}
\bibfield{author}{\bibinfo{person}{Ziyi Wang}, \bibinfo{person}{Haonan Jin}, \bibinfo{person}{Zian Wang}, \bibinfo{person}{Wendong Wang}, {and} \bibinfo{person}{Lanshan Zhang}.} \bibinfo{year}{2026}\natexlab{}.
\newblock \showarticletitle{{LightWM}: Training-Free Hierarchical Working Memory for Small Language Model Agents}. In \bibinfo{booktitle}{\emph{Proceedings of the 43rd International Conference on Machine Learning}} \emph{(\bibinfo{series}{Proceedings of Machine Learning Research}, Vol.~\bibinfo{volume}{306})}. \bibinfo{pages}{127293--127314}.
\newblock
\urldef\tempurl%
\url{https://proceedings.mlr.press/v306/wang26cv.html}
\showURL{%
\tempurl}


\bibitem[Wang et~al\mbox{.}(2025)]%
        {wang2025awm}
\bibfield{author}{\bibinfo{person}{Zora~Zhiruo Wang}, \bibinfo{person}{Jiayuan Mao}, \bibinfo{person}{Daniel Fried}, {and} \bibinfo{person}{Graham Neubig}.} \bibinfo{year}{2025}\natexlab{}.
\newblock \showarticletitle{Agent Workflow Memory}. In \bibinfo{booktitle}{\emph{International Conference on Machine Learning (ICML)}}.
\newblock


\bibitem[Wei et~al\mbox{.}(2022)]%
        {wei2022cot}
\bibfield{author}{\bibinfo{person}{Jason Wei}, \bibinfo{person}{Xuezhi Wang}, \bibinfo{person}{Dale Schuurmans}, \bibinfo{person}{Maarten Bosma}, \bibinfo{person}{Brian Ichter}, \bibinfo{person}{Fei Xia}, \bibinfo{person}{Ed Chi}, \bibinfo{person}{Quoc Le}, {and} \bibinfo{person}{Denny Zhou}.} \bibinfo{year}{2022}\natexlab{}.
\newblock \showarticletitle{Chain-of-Thought Prompting Elicits Reasoning in Large Language Models}. In \bibinfo{booktitle}{\emph{Advances in Neural Information Processing Systems (NeurIPS)}}.
\newblock


\bibitem[Yang et~al\mbox{.}(2026)]%
        {yang2026star}
\bibfield{author}{\bibinfo{person}{Ruiyi Yang}, \bibinfo{person}{Lihuan Li}, \bibinfo{person}{Hao Xue}, {and} \bibinfo{person}{Flora~D. Salim}.} \bibinfo{year}{2026}\natexlab{}.
\newblock \bibinfo{title}{{STAR}: Failure-Aware Markovian Routing for Multi-Agent Spatiotemporal Reasoning}.
\newblock
\newblock
\shownote{arXiv:2605.10057}.


\bibitem[Yao et~al\mbox{.}(2022)]%
        {yao2022webshop}
\bibfield{author}{\bibinfo{person}{Shunyu Yao}, \bibinfo{person}{Howard Chen}, \bibinfo{person}{John Yang}, {and} \bibinfo{person}{Karthik Narasimhan}.} \bibinfo{year}{2022}\natexlab{}.
\newblock \showarticletitle{WebShop: Towards Scalable Real-World Web Interaction with Grounded Language Agents}. In \bibinfo{booktitle}{\emph{Advances in Neural Information Processing Systems (NeurIPS)}}.
\newblock


\bibitem[Yao et~al\mbox{.}(2023a)]%
        {yao2023tot}
\bibfield{author}{\bibinfo{person}{Shunyu Yao}, \bibinfo{person}{Dian Yu}, \bibinfo{person}{Jeffrey Zhao}, \bibinfo{person}{Izhak Shafran}, \bibinfo{person}{Thomas~L. Griffiths}, \bibinfo{person}{Yuan Cao}, {and} \bibinfo{person}{Karthik Narasimhan}.} \bibinfo{year}{2023}\natexlab{a}.
\newblock \showarticletitle{Tree of Thoughts: Deliberate Problem Solving with Large Language Models}. In \bibinfo{booktitle}{\emph{Advances in Neural Information Processing Systems (NeurIPS)}}.
\newblock


\bibitem[Yao et~al\mbox{.}(2023b)]%
        {yao2023react}
\bibfield{author}{\bibinfo{person}{Shunyu Yao}, \bibinfo{person}{Jeffrey Zhao}, \bibinfo{person}{Dian Yu}, \bibinfo{person}{Nan Du}, \bibinfo{person}{Izhak Shafran}, \bibinfo{person}{Karthik Narasimhan}, {and} \bibinfo{person}{Yuan Cao}.} \bibinfo{year}{2023}\natexlab{b}.
\newblock \showarticletitle{ReAct: Synergizing Reasoning and Acting in Language Models}. In \bibinfo{booktitle}{\emph{International Conference on Learning Representations (ICLR)}}.
\newblock


\bibitem[Zhang et~al\mbox{.}(2025)]%
        {zhang2025whowhen}
\bibfield{author}{\bibinfo{person}{Shaokun Zhang}, \bibinfo{person}{Ming Yin}, \bibinfo{person}{Jieyu Zhang}, \bibinfo{person}{Jiale Liu}, \bibinfo{person}{Zhiguang Han}, \bibinfo{person}{Jingyang Zhang}, \bibinfo{person}{Beibin Li}, \bibinfo{person}{Chi Wang}, \bibinfo{person}{Huazheng Wang}, \bibinfo{person}{Yiran Chen}, {et~al\mbox{.}}} \bibinfo{year}{2025}\natexlab{}.
\newblock \showarticletitle{Which agent causes task failures and when? on automated failure attribution of llm multi-agent systems}.
\newblock \bibinfo{journal}{\emph{arXiv preprint arXiv:2505.00212}} (\bibinfo{year}{2025}).
\newblock


\bibitem[Zhang et~al\mbox{.}(2026)]%
        {zhang2026adamem}
\bibfield{author}{\bibinfo{person}{Yunxiang Zhang}, \bibinfo{person}{Yiheng Li}, \bibinfo{person}{Ali Payani}, {and} \bibinfo{person}{Lu Wang}.} \bibinfo{year}{2026}\natexlab{}.
\newblock \showarticletitle{{AdaMEM}: Test-Time Adaptive Memory for Language Agents}. In \bibinfo{booktitle}{\emph{International Conference on Machine Learning (ICML)}}.
\newblock
\newblock
\shownote{arXiv:2606.05684}.


\bibitem[Zhao et~al\mbox{.}(2024)]%
        {zhao2024expel}
\bibfield{author}{\bibinfo{person}{Andrew Zhao}, \bibinfo{person}{Daniel Huang}, \bibinfo{person}{Quentin Xu}, \bibinfo{person}{Matthieu Lin}, \bibinfo{person}{Yong-Jin Liu}, {and} \bibinfo{person}{Gao Huang}.} \bibinfo{year}{2024}\natexlab{}.
\newblock \showarticletitle{ExpeL: LLM Agents Are Experiential Learners}. In \bibinfo{booktitle}{\emph{AAAI Conference on Artificial Intelligence}}.
\newblock


\bibitem[Zhao(2026)]%
        {zhao2026grade}
\bibfield{author}{\bibinfo{person}{Yue Zhao}.} \bibinfo{year}{2026}\natexlab{}.
\newblock \bibinfo{title}{{GRADE}: Graph Representation of {LLM} Agent Dependency and Execution}.
\newblock
\urldef\tempurl%
\url{https://arxiv.org/abs/2606.22741v3}
\showURL{%
\tempurl}
\newblock
\shownote{arXiv:2606.22741v3}.


\bibitem[Zheng et~al\mbox{.}(2024)]%
        {zheng2024synapse}
\bibfield{author}{\bibinfo{person}{Longtao Zheng}, \bibinfo{person}{Rundong Wang}, \bibinfo{person}{Xinrun Wang}, {and} \bibinfo{person}{Bo An}.} \bibinfo{year}{2024}\natexlab{}.
\newblock \showarticletitle{Synapse: Trajectory-as-Exemplar Prompting with Memory for Computer Control}. In \bibinfo{booktitle}{\emph{International Conference on Learning Representations (ICLR)}}.
\newblock


\bibitem[Zhou et~al\mbox{.}(2024b)]%
        {zhou2024lats}
\bibfield{author}{\bibinfo{person}{Andy Zhou}, \bibinfo{person}{Kai Yan}, \bibinfo{person}{Michal Shlapentokh-Rothman}, \bibinfo{person}{Haohan Wang}, {and} \bibinfo{person}{Yu-Xiong Wang}.} \bibinfo{year}{2024}\natexlab{b}.
\newblock \showarticletitle{Language Agent Tree Search Unifies Reasoning, Acting, and Planning in Language Models}. In \bibinfo{booktitle}{\emph{International Conference on Machine Learning (ICML)}}.
\newblock


\bibitem[Zhou et~al\mbox{.}(2025)]%
        {zhou2025agentfly}
\bibfield{author}{\bibinfo{person}{Huichi Zhou} {et~al\mbox{.}}} \bibinfo{year}{2025}\natexlab{}.
\newblock \bibinfo{title}{{AgentFly}: Fine-tuning {LLM} Agents without Fine-tuning {LLMs}}.
\newblock
\newblock
\shownote{arXiv:2508.16153}.


\bibitem[Zhou et~al\mbox{.}(2024a)]%
        {zhou2024webarena}
\bibfield{author}{\bibinfo{person}{Shuyan Zhou}, \bibinfo{person}{Frank~F. Xu}, \bibinfo{person}{Hao Zhu}, \bibinfo{person}{Xuhui Zhou}, \bibinfo{person}{Robert Lo}, \bibinfo{person}{Abishek Sridhar}, \bibinfo{person}{Xianyi Cheng}, \bibinfo{person}{Tianyue Ou}, \bibinfo{person}{Yonatan Bisk}, \bibinfo{person}{Daniel Fried}, \bibinfo{person}{Uri Alon}, {and} \bibinfo{person}{Graham Neubig}.} \bibinfo{year}{2024}\natexlab{a}.
\newblock \showarticletitle{{WebArena}: A Realistic Web Environment for Building Autonomous Agents}. In \bibinfo{booktitle}{\emph{International Conference on Learning Representations (ICLR)}}.
\newblock


\bibitem[Zhu et~al\mbox{.}(2026a)]%
        {toolmaze2026}
\bibfield{author}{\bibinfo{person}{Dongsheng Zhu}, \bibinfo{person}{Xuchen Ma}, \bibinfo{person}{Yucheng Shen}, \bibinfo{person}{Xiang Li}, \bibinfo{person}{Yukun Zhao}, \bibinfo{person}{Shuaiqiang Wang}, \bibinfo{person}{Lingyong Yan}, {and} \bibinfo{person}{Dawei Yin}.} \bibinfo{year}{2026}\natexlab{a}.
\newblock \bibinfo{title}{When Tools Fail: Benchmarking Dynamic Replanning and Anomaly Recovery in {LLM} Agents}.
\newblock
\urldef\tempurl%
\url{https://arxiv.org/abs/2606.05806}
\showURL{%
\tempurl}
\newblock
\shownote{arXiv:2606.05806}.


\bibitem[Zhu et~al\mbox{.}(2025)]%
        {zhu2026agentdebug}
\bibfield{author}{\bibinfo{person}{Kunlun Zhu}, \bibinfo{person}{Zijia Liu}, \bibinfo{person}{Bingxuan Li}, \bibinfo{person}{Muxin Tian}, \bibinfo{person}{Yingxuan Yang}, \bibinfo{person}{Jiaxun Zhang}, \bibinfo{person}{Pengrui Han}, \bibinfo{person}{Qipeng Xie}, \bibinfo{person}{Fuyang Cui}, \bibinfo{person}{Weijia Zhang}, \bibinfo{person}{Xiaoteng Ma}, \bibinfo{person}{Xiaodong Yu}, \bibinfo{person}{Gowtham Ramesh}, \bibinfo{person}{Jialian Wu}, \bibinfo{person}{Zicheng Liu}, \bibinfo{person}{Pan Lu}, \bibinfo{person}{James Zou}, {and} \bibinfo{person}{Jiaxuan You}.} \bibinfo{year}{2025}\natexlab{}.
\newblock \bibinfo{title}{Where {LLM} Agents Fail and How They Can Learn From Failures}.
\newblock
\urldef\tempurl%
\url{https://arxiv.org/abs/2509.25370}
\showURL{%
\tempurl}
\newblock
\shownote{arXiv:2509.25370}.


\bibitem[Zhu et~al\mbox{.}(2026b)]%
        {agentdebugx2026}
\bibfield{author}{\bibinfo{person}{Kunlun Zhu}, \bibinfo{person}{Xuyan Ye}, \bibinfo{person}{Zhiguang Han}, \bibinfo{person}{Yuchen Zhao}, \bibinfo{person}{Bingxuan Li}, \bibinfo{person}{Weijia Zhang}, \bibinfo{person}{Muxin Tian}, \bibinfo{person}{Xiangru Tang}, \bibinfo{person}{Pan Lu}, \bibinfo{person}{James Zou}, \bibinfo{person}{Jiaxuan You}, {and} \bibinfo{person}{Heng Ji}.} \bibinfo{year}{2026}\natexlab{b}.
\newblock \bibinfo{title}{{AgentDebugX}: An Open-Source Toolkit for Failure Observability, Attribution, and Recovery in {LLM} Agents}.
\newblock
\urldef\tempurl%
\url{https://arxiv.org/abs/2607.18754}
\showURL{%
\tempurl}
\newblock
\shownote{arXiv:2607.18754}.


\end{thebibliography}
